\documentclass[letterpaper]{article}
\PassOptionsToPackage{table}{xcolor}
\usepackage{aaai2027-arxiv}
\usepackage[hyphens]{url}
\usepackage{graphicx}
\usepackage{natbib}
\usepackage{caption}
\usepackage{amsmath,amssymb,mathrsfs}
\usepackage{booktabs,multirow,colortbl,arydshln}
\usepackage{comment,changepage}
\usepackage{enumitem,pifont}
\usepackage[linesnumbered,ruled,vlined]{algorithm2e}
\usepackage{subcaption}
\usepackage[hidelinks]{hyperref}
\hypersetup{pdftitle={Alignment-Gated Cross-View Learning for Reference-Guided Skill Assessment},pdfauthor={Kanglei Zhou, Weiyi Dong, Chen Xie, Liyuan Wang}}
\usepackage{cleveref}
\newcommand{\myPara}[1]{\noindent\textbf{#1}}

\newcommand{\cmark}{\ding{51}}
\newcommand{\xmark}{\ding{55}}
\crefname{equation}{Eq.}{Eqs.}
\crefname{section}{Sect.}{Sects.}
\Crefname{section}{Sect.}{Sects.}
\crefname{figure}{Fig.}{Figs.}
\Crefname{figure}{Fig.}{Figs.}
\crefname{table}{Tab.}{Tabs.}
\Crefname{table}{Tab.}{Tabs.}
\crefname{appendix}{Appendix}{Appendices}
\Crefname{appendix}{Appendix}{Appendices}
\crefname{algocf}{Algorithm}{Algorithms}
\Crefname{algocf}{Algorithm}{Algorithms}
\title{Alignment-Gated Cross-View Learning for Reference-Guided Skill Assessment}
\author{Kanglei Zhou\equalcontrib, Weiyi Dong\equalcontrib, Chen Xie\equalcontrib,
Liyuan Wang\thanks{Corresponding author: liyuanwang@tsinghua.edu.cn.}}
\affiliations{Department of Psychological and Cognitive Sciences, Tsinghua University}

\begin{document}

\maketitle

\begin{abstract}
Reference-guided skill assessment compares learner executions with expert demonstrations to provide feedback for embodied systems. Existing methods lack explicit stage-level correspondence across the ego--exo viewpoint gap. Our empirical analysis links prediction errors to temporal and viewpoint mismatches, suggesting reliance on timing or camera artifacts. We propose Follow the Pro (FtP), a feature-level framework coupling procedural alignment with alignment-gated cross-view learning. Assuming coarse stage progression despite variations in execution pace, FtP discovers latent stages from exocentric demonstrations and estimates soft stage-to-clip posteriors for egocentric executions under a weak stage-order prior. These posteriors support stage-aligned comparison and gate contrastive learning, enforcing cross-view invariance only between confidently matched stages. Experiments on EgoExoLearn and EgoExo-Fitness show relative gains of 3.04\%--16.18\% over the strongest baselines under matched settings. Stratified analyses indicate substantially weaker associations between temporal/viewpoint bias proxies and FtP errors.
\end{abstract}

\begin{links}
\textbf{Code} --- \href{https://github.com/wd113846-ship-it/FollowThePro}{\nolinkurl{github.com/wd113846-ship-it/FollowThePro}}
\end{links}

\section{Introduction}

Reference-guided skill assessment \cite{huang2024egoexolearn,li2024egoexo} evaluates learner executions with respect to expert demonstrations, providing practical feedback for embodied systems and intelligent training \cite{zhou2026comprehensive}. Unlike conventional skill assessment~\cite{doughty2018s}, which typically evaluates a single video or ranks same-view pairs, this problem requires identifying corresponding procedural stages across executions while bridging the ego--exo viewpoint gap. This requires explicit joint alignment of procedural progress and cross-view semantics.

\begin{figure}[!t]
    \begingroup
        \phantomsubcaption\label{fig:performance_bar-a}
        \phantomsubcaption\label{fig:performance_bar-b}
    \endgroup
    \centering
    \includegraphics[width=\linewidth,clip,trim=180 170 200 175]{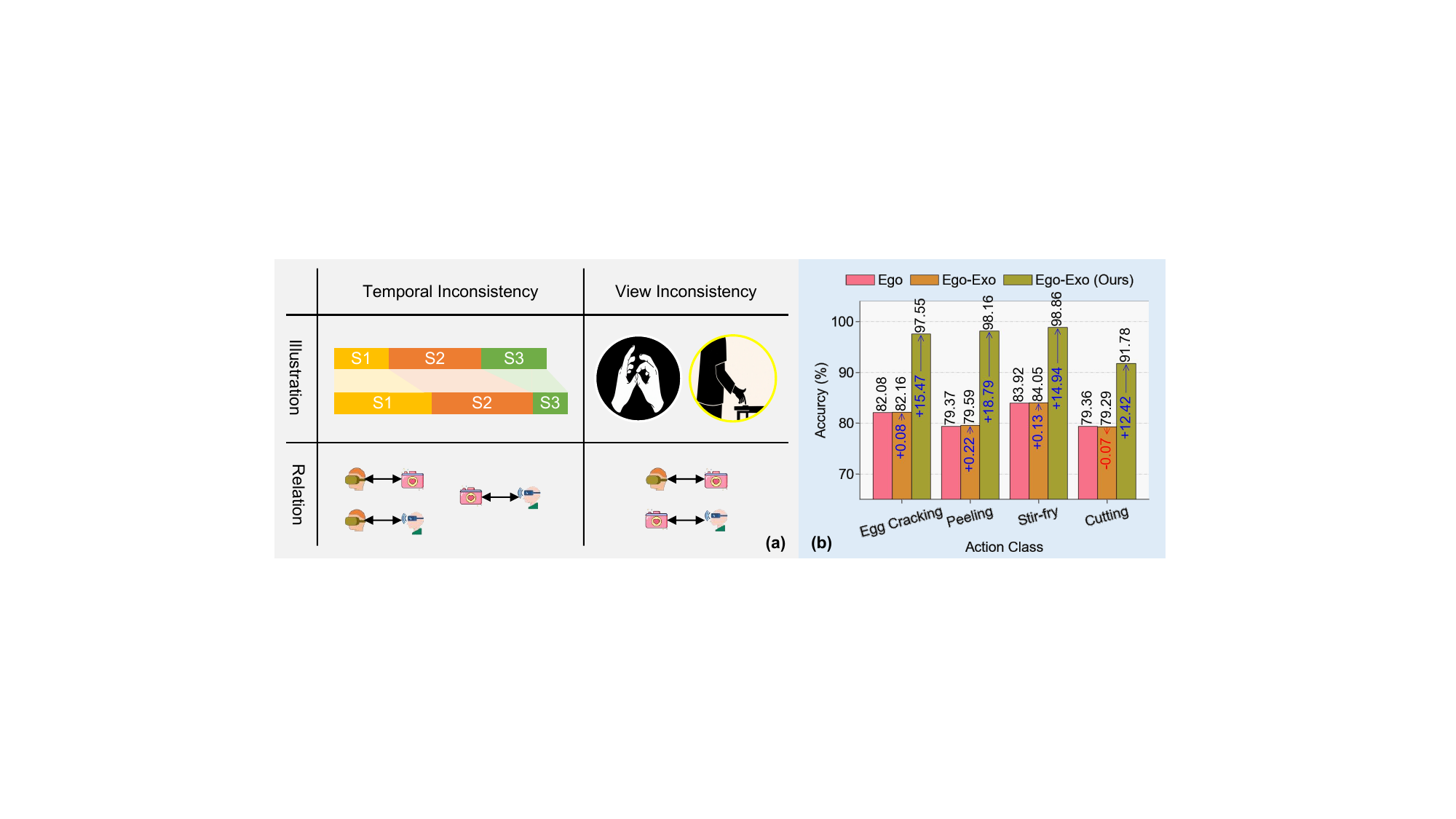}
    \par
    \caption{
        Motivation.
        \subref*{fig:performance_bar-a} Reference-guided skill assessment requires handling both temporal inconsistency and ego--exo viewpoint inconsistency.
        \subref*{fig:performance_bar-b} Existing baselines obtain limited gains from exocentric cues on EgoExoLearn, while our alignment-gated design consistently improves performance.
    }
    \label{fig:performance_bar}
\end{figure}

Existing approaches include pairwise egocentric ranking with an exocentric reference~\cite{huang2024egoexolearn} and egocentric assessment guided by exocentric demonstrations~\cite{li2024egoexo}. They typically rely on procedural modeling, exocentric-cue fusion, or triplet-based ranking, but lack explicit stage-level cross-view correspondence. As shown in \cref{fig:performance_bar}, this leads to limited gains from exocentric cues and even performance degradation, since temporal misalignment can cause mismatched phase comparison and viewpoint discrepancies can make camera-related cues be mistaken for skill differences. This raises a natural question: to what extent do current models rely on \emph{temporal and viewpoint artifacts} rather than execution quality?

\begin{figure}[t]
    \begingroup
        \phantomsubcaption\label{fig:temporal_comparison-a}
        \phantomsubcaption\label{fig:temporal_comparison-b}
        \phantomsubcaption\label{fig:temporal_comparison-c}
        \phantomsubcaption\label{fig:temporal_comparison-d}
    \endgroup
    \centering
    \includegraphics[width=\linewidth]{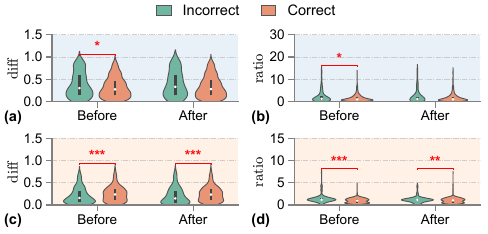}
    \caption{Sampling-rate mismatch before and after FtP on (a,b) Egg Cracking and (c,d) Peeling. Stars indicate MWU significance: * $p<.05$, ** $p<.01$, and *** $p<.001$.}
    \label{fig:temporal_comparison}
\end{figure}

To answer this question, we conduct a proxy-based empirical analysis of temporal and viewpoint biases. Directly quantifying ego--exo stage mismatch is difficult because viewpoint, pace, and visibility vary simultaneously. We therefore analyze all available ego--ego prediction pairs across multiple actions using complementary temporal/viewpoint bias proxies, which provides a conservative diagnostic setting with milder viewpoint shifts than ego--exo pairs. The results (\cref{fig:temporal_comparison,fig:view_comparison}) show that prediction errors are associated with temporal and viewpoint mismatches, suggesting reliance on timing or camera artifacts rather than true execution quality.

These findings suggest that robust reference-guided skill assessment requires more than generic temporal alignment or global view-invariant learning. The key difficulty is deciding \emph{where} cross-view invariance should be learned: enforcing invariance across unmatched stages may mix different procedural phases, whereas ignoring cross-view discrepancy may preserve camera artifacts. We therefore propose Follow the Pro (\textbf{FtP}), an alignment-gated cross-view learning framework. FtP first estimates soft stage-level correspondences between the expert demonstration and learner executions under a weak stage-order prior. Instead of using these correspondences only for feature aggregation, FtP treats the alignment posterior as a reliability signal to gate contrastive cross-view learning. In this way, invariance is enforced only between confidently matched stages, enabling stage-consistent comparison while reducing camera-cue leakage.
 
Our contributions are threefold. First, we provide empirical evidence that unreliable reference-guided skill assessment is closely associated with \textbf{the lack of explicit stage-level cross-view correspondence}, as prediction errors correlate with temporal and viewpoint mismatches. Second, we propose \textbf{alignment-gated cross-view learning}, which uses soft demonstration-stage posteriors not only for stage-consistent comparison but also as reliability gates for cross-view invariance. Third, FtP improves \textbf{egocentric ranking and assessment} by 3.04\%--16.18\% relative to the strongest baselines under matched settings on EgoExoLearn and EgoExo-Fitness, with substantially weaker temporal/viewpoint bias associations.

\section{Related Work}
\myPara{Action Quality Assessment.}
Action Quality Assessment (AQA)~\cite{zhou2026comprehensive,parmar2016measuring,parmar2019action,yu2021group,xu2022finediving,li2024continual} evaluates action execution quality from video. Absolute scoring methods~\cite{parmar2019and,zhou2025phi,zeng2020hybrid} regress continuous scores aligned with expert ratings, often using 3D CNNs~\cite{carreira2017quo} or video transformers~\cite{liu2022video}. Contrastive methods~\cite{yu2021group,xu2024procedure,ke2024two} learn relative quality through pairwise or listwise ranking~\cite{bai2022action,gedamu2023fine}, sometimes with segment-level attention or subaction modeling~\cite{gedamu2024self,pan2019action}. Multimodal extensions integrate optical flow, audio, or language cues~\cite{zeng2024multimodal,xu2024vision,xia2023skating,xu2025language}, with adaptive fusion aligning visual and textual modalities~\cite{zhou2026dualalign}. Most AQA methods assume single-view inputs and globally aggregate features before comparison. Stage segmentation and procedure modeling~\cite{xu2022finediving,xu2024fineparser} capture temporal structure but mainly target exocentric videos, step localization, or annotated procedures. These methods do not directly address reference-guided ego--exo assessment, which requires jointly handling stage correspondence and viewpoint discrepancy.

\myPara{Skill Assessment and Temporal Alignment.}
Skill assessment~\cite{zia2015automated,luo2024rhythmer,zhang2023adaptive,bertasius2017baller,doughty2018s,doughty2019pros} evaluates action proficiency in surgery, sports, and procedural training. Early approaches regress expert scores, whereas later work adopts pairwise ranking to reduce annotation cost~\cite{doughty2018s,doughty2019pros} and develops ranking-based skill models~\cite{luo2024rhythmer,zhang2023adaptive}. Extensions address task transfer~\cite{pan2021adaptive}, long-term domain shifts~\cite{zhou2025phi}, and continual assessment~\cite{li2024continual,zhou2024magr}. MAGR++~\cite{zhou2026amagr} mitigates feature drift through adaptive fine-tuning and feature rectification. Temporal alignment methods~\cite{dvornik2021drop,chowdhury2024opel} provide ordered video correspondence but mainly target alignment or recognition rather than reference-guided skill comparison. Temporal alignment alone does not resolve the ego--exo viewpoint gap, while global cross-view invariance may mix features from different procedural stages.

\myPara{Egocentric and Ego--Exo Video Understanding.}
Egocentric and ego--exo video understanding addresses first-person motion, occlusion, and viewpoint shifts~\cite{li2024egoexo,rahmaniboldaji2025human,zhao2025egopressure,munasinghe2025videoglamm}. Cross-view methods explore view-invariant learning~\cite{xue2022advancing}, domain adaptation~\cite{xia2022incomplete}, and knowledge distillation~\cite{li2021ego}, sometimes with gaze supervision~\cite{huang2024egoexolearn}. Recent ego--exo benchmarks study pairwise egocentric ranking with an exocentric reference~\cite{huang2024egoexolearn} and egocentric assessment guided by exocentric demonstrations~\cite{li2024egoexo}. Existing solutions adapt prior skill models or fuse exocentric cues without explicit stage-level cross-view correspondence. FtP couples ordered stage alignment with alignment-gated contrastive learning, enforcing cross-view invariance only between confidently matched procedural stages.

\section{Empirical Analysis} \label{sec:preliminary_analysis}
\cref{fig:performance_bar} shows that exocentric cues bring only marginal gains and may even degrade performance. This raises a natural question: to what extent do current models rely on temporal and viewpoint artifacts rather than execution quality? Directly quantifying ego--exo stage mismatch is difficult because viewpoint, pace, and visibility vary simultaneously. We therefore analyze all available ego--ego prediction pairs across multiple actions using complementary temporal/viewpoint proxies. This provides a conservative diagnostic setting: ego--ego pairs have milder viewpoint shifts than ego--exo pairs, so any observed bias association suggests that timing and camera artifacts can already affect skill judgment under easier cross-view conditions. Representative examples appear in \cref{fig:temporal_comparison,fig:view_comparison}, with full statistics in the appendices.

\myPara{Does Temporal Asynchrony Bias Assessment?}
Each video of duration $T_v$ is uniformly resampled to $N$ frames, defining an effective sampling rate $\mathrm{SR}_v=N/T_v$. For a pair $(v_1,v_2)$, we measure pacing mismatch by
$\mathrm{diff}=\lvert \mathrm{SR}_1-\mathrm{SR}_2\rvert$ and $\mathrm{ratio}=\mathrm{SR}_1/\mathrm{SR}_2(=T_2/T_1)$.
Pairs are split by prediction correctness, and $\mathrm{diff}$/$\mathrm{ratio}$ are compared using Mann--Whitney U (MWU) and Welch's $t$-tests (\cref{fig:temporal_comparison}).
Before FtP, correct and incorrect predictions differ significantly in both proxies for Egg Cracking and Peeling, although the direction of the differences varies across actions and proxies. For Stir-fry, the ratio differs significantly between correct and incorrect predictions ($p_{\mathrm{MWU}}=1.95\times10^{-6}$), whereas the difference proxy does not ($p_{\mathrm{MWU}}=.309$). Cutting shows test-dependent evidence for the ratio ($p_{\mathrm{MWU}}=8.84\times10^{-4}$ versus $p_{\mathrm{Welch}}=.280$). These action-dependent associations persist despite uniform frame resampling, suggesting that reliable comparison should reason over corresponding procedural stages rather than global feature aggregation.

\myPara{Does Viewpoint Inconsistency Bias Assessment?} \label{sec:viewshift}
We further analyze whether prediction errors are associated with viewpoint differences. For each video, we estimate per-frame pose, recover $(\mathbf{R}_t,\mathbf{t}_t)$, and compute the camera center $\mathbf{r}(t)=-\mathbf{R}_t^{\top}\mathbf{t}_t$. After smoothing, we average over time to obtain $\bar{\mathbf{r}}$. In a gravity-aligned frame, viewpoint offsets for a pair are
$
\Delta x=|\bar r_{1,x}-\bar r_{2,x} |,\ 
\Delta y=|\bar r_{1,y}-\bar r_{2,y} |,\ 
\Delta z=|\bar r_{1,z}-\bar r_{2,z} |.
$
Pairs are again split by prediction correctness and compared using MWU and Welch's $t$-tests (\cref{fig:view_comparison}).
Before FtP, viewpoint effects are both axis- and action-dependent. Egg Cracking exhibits significant differences along the $\Delta y$ and $\Delta z$ axes but not $\Delta x$, whereas Peeling shows a significant difference only along $\Delta x$. Stir-fry shows only marginal evidence along $\Delta z$ ($p_{\mathrm{Welch}}=.0455$), while Cutting shows no significant differences along any axis (all $p_{\mathrm{Welch}}\geq.0544$). This heterogeneity indicates that viewpoint bias does not appear as a uniform global shift across actions. Therefore, a single global view-invariance constraint may be suboptimal. Cross-view learning should instead follow reliable correspondences between procedural stages across executions.

\begin{figure}[t]
    \begingroup
        \phantomsubcaption\label{fig:view_comparison-a}
        \phantomsubcaption\label{fig:view_comparison-b}
        \phantomsubcaption\label{fig:view_comparison-c}
        \phantomsubcaption\label{fig:view_comparison-d}
        \phantomsubcaption\label{fig:view_comparison-e}
        \phantomsubcaption\label{fig:view_comparison-f}
    \endgroup
    \centering
    \includegraphics[width=\linewidth]{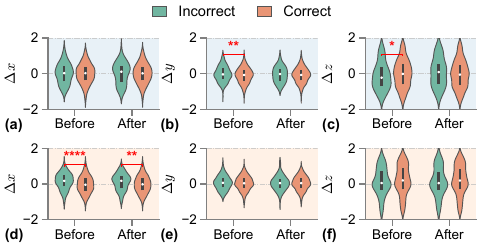}
    \par
    \caption{Camera-position differences on (a--c) Egg Cracking and (d--f) Peeling. Stars indicate Welch significance: * $p<.05$, ** $p<.01$, *** $p<.001$, and **** $p<10^{-4}$.}
    \label{fig:view_comparison}
\end{figure}

\begin{figure*}[!t]
    \centering
    \includegraphics[width=0.95\linewidth,clip,trim=12 102 10 102]{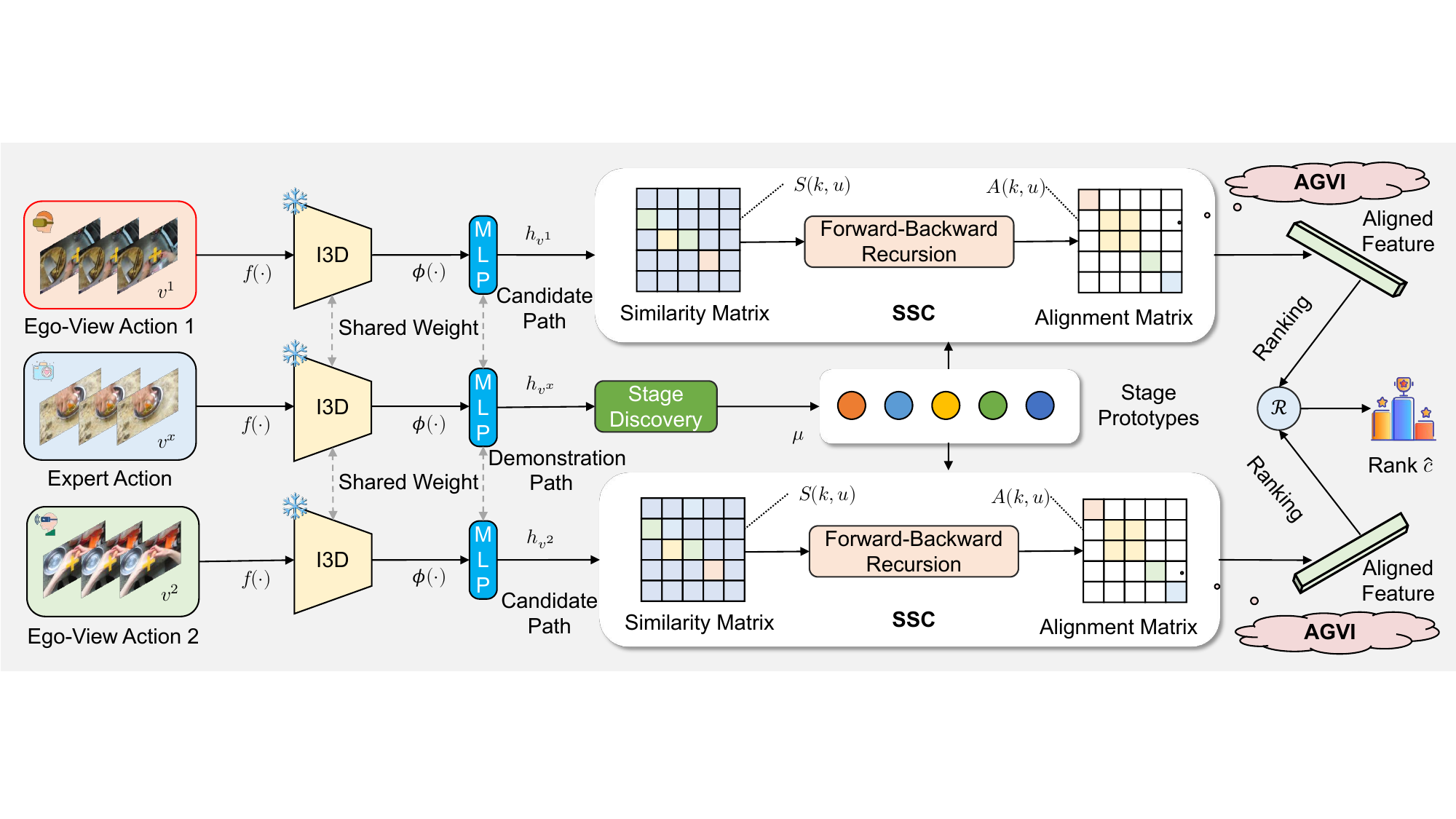}
    \caption{
    Overview of FtP.
    An exo-view demonstration and two ego-view candidates are converted into clip-level features.
    SSC estimates soft stage-to-clip correspondences from the demonstration to each candidate, producing stage-consistent features.
    AGVI gates cross-view contrastive learning with these correspondences.
    The aligned features are compared to predict $\hat{c}$.
    }
    \label{fig:framework}
\end{figure*}

\section{Methodology: Follow the Pro (FtP)}

The above observations suggest that existing models are limited not simply by insufficient exocentric cues, but by the absence of stage-level cross-view correspondence. Robust skill assessment therefore requires more than generic temporal alignment or global view-invariant learning: it must align executions to comparable procedural stages under variable pace and enforce cross-view invariance only at trustworthy correspondences. Motivated by this principle, we propose Follow the Pro (\textbf{FtP}), an alignment-gated framework that uses soft demonstration-stage posteriors not only to construct stage-consistent representations for comparison, but also to gate where cross-view invariance should be learned.

\myPara{Framework Overview.}
As shown in \cref{fig:framework}, FtP consists of \textit{Soft Stage Correspondence (SSC)} for demonstration-to-candidate stage matching and \textit{Alignment-Gated View Invariance (AGVI)} for correspondence-gated cross-view learning.
Given a triplet $(v^{x},v^{1},v^{2})$, we extract frozen I3D~\cite{carreira2017quo} clip features and project them to $h_v(u)\in\mathbb{R}^{d'}$.
SSC discovers $K$ latent stages from the demonstration and computes a soft stage-to-clip posterior $A$ under a weak stage-order prior.
The posterior $A$ aggregates stage-consistent features $\tilde H_v$ and weights stage-level AGVI updates by correspondence confidence.
A shared scoring head $\psi$ maps each aligned sequence to a scalar $s_i=\psi(\tilde H_{v^{i}})$. The score difference $s_1-s_2$ predicts the pairwise preference, with the higher-scoring execution selected as $\hat c$.

\myPara{Overall Objective.}
The training objective combines pairwise ranking, alignment-gated view invariance, and mild posterior regularization. Let $y=+1$ if $c=1$ and $y=-1$ otherwise. The pairwise ranking loss is
\begin{equation}
\mathcal{L}_{\mathrm{rank}}
= \log\!\big(1 + \exp\!\big(-y\,(s_1-s_2)\big)\big).
\end{equation}
The overall objective for each triplet is
\begin{equation}
\mathcal{L}
= \mathcal{L}_{\mathrm{rank}}
+ \lambda_{\mathrm{reg}}\,\mathcal{L}_{\mathrm{reg}}
+ \lambda_{\mathrm{AGVI}}\,\mathcal{L}_{\mathrm{AGVI}}.
\end{equation}
Here $\mathcal{L}_{\mathrm{reg}}$ (\cref{eq:l_reg}) stabilizes the stage-correspondence posterior, while $\mathcal{L}_{\mathrm{AGVI}}$ (\cref{eq:agvi}) applies alignment-weighted contrastive learning to high-confidence stage--clip correspondences. The coefficients $\lambda_{\mathrm{reg}}$ and $\lambda_{\mathrm{AGVI}}$ balance the auxiliary loss terms against the ranking objective.

\subsection{Soft Stage Correspondence (SSC)}\label{sec:ssc}

\myPara{Motivation and Goal.}
SSC estimates soft stage-level correspondences between a fixed demonstration and each candidate execution. Rather than assuming known step boundaries, SSC discovers $K$ latent stages from the demonstration and computes a differentiable stage-to-clip posterior for the candidate. A weak stage-order prior is used to respect coarse procedural progress while allowing onset offsets, pace variation, and unequal procedural stage durations.

\begin{figure}[!t]
    \begingroup
        \phantomsubcaption\label{fig:fb-a}
        \phantomsubcaption\label{fig:fb-b}
    \endgroup
    \centering
    \includegraphics[width=0.75\linewidth,clip,trim=220 155 220 155]{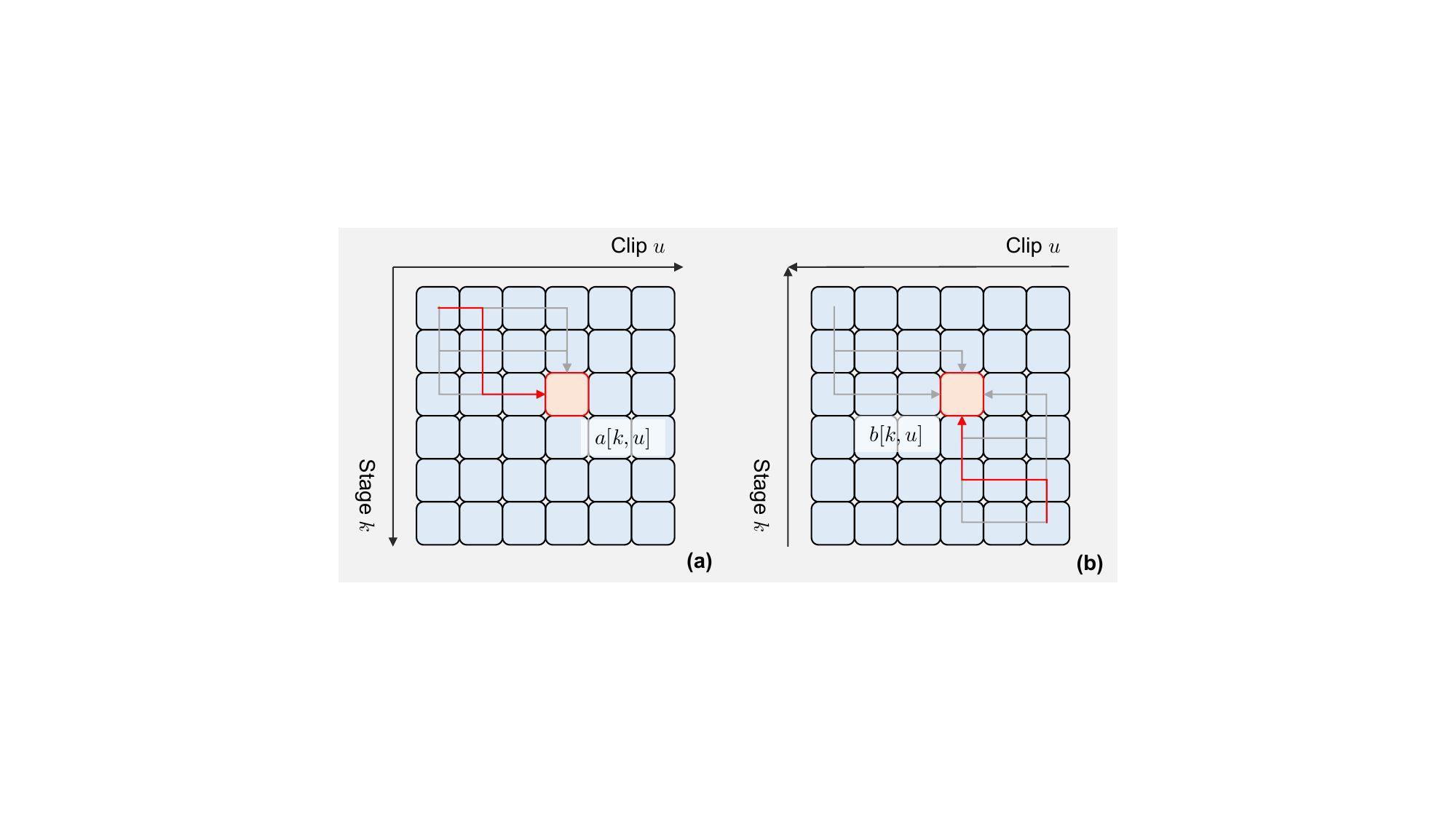}
    \par
    \caption{Forward \subref*{fig:fb-a} and  backward \subref*{fig:fb-b}.}
    \label{fig:fb}
\end{figure}

\myPara{Stage Discovery on the Demonstration.}
Given the demonstration $v^{x}$ with $T_x$ clips and projected features
$h_{v^{x}}(t)\in\mathbb{R}^{d'}$ for $t=1,\ldots,T_x$, SSC assigns each demonstration clip to $K$ latent stages with soft membership. The per-clip stage posterior is parameterized by a small MLP $g(\cdot)$:
\begin{equation}
Z_x(t,k)=\mathrm{softmax}_{k}\big(g(h_{v^{x}}(t))\big),
\end{equation}
where $\sum_{k=1}^{K} Z_x(t,k)=1$ and $Z_x(t,k)\in[0,1]$.
The $k$-th prototype uses membership-weighted pooling
\begin{equation}
\mu_k =
\frac{
\sum_{t=1}^{T_x} Z_x(t,k)\,h_{v^{x}}(t)
}{
\sum_{t=1}^{T_x} Z_x(t,k)
}.
\end{equation}
These prototypes serve as demonstration-stage anchors for subsequent correspondence estimation.

\myPara{Stage-to-Clip Similarity.}
Given a candidate video $v$ with $T_v$ clips and projected features $h_v(u)$ for $u=1,\ldots,T_v$, SSC computes the similarity between each demonstration stage prototype and each candidate clip feature
\begin{equation}
S[k,u]=\mathrm{sim}\!\big(\mu_k,h_v(u)\big),
\end{equation}
where $\mathrm{sim}(\cdot,\cdot)$ denotes cosine similarity after projection.

\myPara{Ordered Correspondence Lattice.}
We formulate stage--clip matching on a $K\times T_v$ ordered lattice, where each node $(k,u)$ represents assigning candidate clip $u$ to demonstration stage $k$. The lattice uses two elementary moves: extending a stage over time, $(k,u-1)\!\to\!(k,u)$, and moving to the next stage, $(k-1,u)\!\to\!(k,u)$. This encodes coarse stage order while allowing stage boundaries and durations to vary.

To softly favor coherent progression without requiring exact temporal synchronization, we introduce a scale-free weak stage-order prior $B[k,u]=-\left|\frac{k}{K}-\frac{u}{T_v}\right|$.
Together, the similarity and prior define the following node weights
\begin{equation}
w[k,u]=
\exp\!\left(
\frac{S[k,u]}{\tau}
+\lambda_{\mathrm{ord}} B[k,u]
\right),
\end{equation}
where $\tau>0$ controls sharpness and $\lambda_{\mathrm{ord}}\ge0$ controls the strength of the weak stage-order prior.

\myPara{Forward--Backward Marginalization.}
\cref{fig:fb} illustrates how SSC estimates correspondence by marginalizing over valid ordered paths. The resulting soft posterior retains alternative matches when stage boundaries or local timing are ambiguous, instead of committing to a single alignment path.

Let $\alpha_{k,u}$ denote the log-sum of all valid path weights from $(1,1)$ to $(k,u)$.
With $\mathrm{LSE}(x,y)=\log(e^x+e^y)$, we initialize
$\alpha_{1,1}=\log w[1,1]$,
and set the boundary recursions as
\begin{equation}
\alpha_{1,u}=\log w[1,u]+\alpha_{1,u-1},\quad u>1,
\end{equation}
\begin{equation}
\alpha_{k,1}=\log w[k,1]+\alpha_{k-1,1},\quad k>1.
\end{equation}
For internal nodes, the forward recursion is
\begin{equation*}
\alpha_{k,u}
=
\log w[k,u]
+
\mathrm{LSE}\!\left(
\alpha_{k,u-1},
\alpha_{k-1,u}
\right),
\quad k,u>1.
\end{equation*}
Similarly, let $\beta_{k,u}$ denote the log-sum of all valid path weights from $(k,u)$ to $(K,T_v)$, inclusive.
We initialize
$\beta_{K,T_v}=\log w[K,T_v]$
with boundary recursions
\begin{equation}
\beta_{K,u}=\log w[K,u]+\beta_{K,u+1},\quad u<T_v,
\end{equation}
\begin{equation}
\beta_{k,T_v}=\log w[k,T_v]+\beta_{k+1,T_v},\quad k<K.
\end{equation}
For internal nodes, the backward recursion is
\begin{equation*}
\beta_{k,u}
=
\log w[k,u]
+
\mathrm{LSE}\!\left(
\beta_{k,u+1},
\beta_{k+1,u}
\right),
~ k<K,\ u<T_v.
\end{equation*}

The log-normalizer over all valid paths is
\begin{equation}
\log Z=\alpha_{K,T_v}=\beta_{1,1}.
\end{equation}
The unnormalized node posterior is then
\begin{equation}
A^{\mathrm{glob}}_{k,u}
=
\exp\!\left(
\alpha_{k,u}
+
\beta_{k,u}
-
\log w[k,u]
-
\log Z
\right),
\end{equation}
where $\log w[k,u]$ is subtracted because the node weight is counted in both $\alpha_{k,u}$ and $\beta_{k,u}$.
We then normalize the node posteriors over candidate clips within each stage
\begin{equation}
A[k,u]=
{
A^{\mathrm{glob}}_{k,u}
/
\sum_{u'=1}^{T_v} A^{\mathrm{glob}}_{k,u'}
},
\end{equation}
so that $\sum_{u=1}^{T_v}A[k,u]=1$. Each row is a conditional distribution over candidate clips for one demonstration stage. This normalization supports both feature aggregation and entropy-based confidence estimation. Given the similarity lattice, each forward and backward pass visits $K T_v$ nodes. Marginalization therefore takes $\mathcal{O}(KT_v)$ time per candidate while retaining all admissible ordered paths.

\myPara{Aligned Features.}
Using the posterior $A$, SSC aggregates candidate clip features into stage-consistent representations:
\begin{equation}
\tilde h_v(k)=\sum_{u=1}^{T_v} A[k,u]\,h_v(u).
\end{equation}
This produces a sequence of aligned features
$\tilde H_v=[\tilde h_v(1),\ldots,\tilde h_v(K)]$, which represents the candidate execution in the demonstration-stage space.

\myPara{Posterior Regularization.}
To discourage overly concentrated correspondences, we apply a weak negative-entropy regularizer to the stage-conditional rows of $A$
\begin{equation} \label{eq:l_reg}
\mathcal{L}_{\mathrm{reg}}
=
\frac{1}{K\log T_v}
\sum_{k=1}^{K}\sum_{u=1}^{T_v}
A[k,u]\log\!\big(A[k,u]+\varepsilon\big),
\end{equation}
where $\varepsilon>0$ ensures numerical stability. This is negative normalized row entropy, so minimizing it encourages smoother posteriors. Since AGVI confidence decreases with row entropy, the weak regularizer discourages uniformly saturated gate weights. The stage-order prior and ranking objective still guide correspondence toward useful procedural matches.

\subsection{Alignment-Gated View Invariance (AGVI)}\label{sec:agvi}

\myPara{Motivation and Goal.}
Global view-invariant learning may mix unrelated procedural phases when videos are temporally asynchronous. AGVI combines video-level consistency after SSC aggregation with confidence-weighted stage contrast. Both terms use the same stage correspondence, with confidence controlling the strength of stage-level regularization.

\myPara{Video-Level View Consistency.}
Let $\tilde h_v(k)$ be the SSC-aligned candidate feature at stage $k$. We form stage-aware global descriptors by averaging over stages:
\begin{equation}
z^x=\frac{1}{K}\sum_{k=1}^{K}\mu_k,
\qquad
z^v=\frac{1}{K}\sum_{k=1}^{K}\tilde h_v(k).
\end{equation}
We encourage video-level ego--exo agreement with a symmetric InfoNCE loss on these stage-aware global descriptors
\begin{equation*}
\mathcal{L}_{\mathrm{vid}}
=
\ell_{\mathrm{NCE}}(z^x,z^v;\tau_v,\mathcal{N}_{\mathrm{vid}})
+
\ell_{\mathrm{NCE}}(z^v,z^x;\tau_v,\mathcal{N}_{\mathrm{vid}}),
\end{equation*}
For anchor $a$, positive $p$, and negatives $\mathcal{N}$, we use
\begin{equation*}
\ell_{\mathrm{NCE}}(a,p;\tau,\mathcal{N})
=
-\log
\frac{
\exp(\mathrm{sim}(a,p)/\tau)
}{
\sum_{z\in\{p\}\cup\mathcal{N}}
\exp(\mathrm{sim}(a,z)/\tau)
}.
\end{equation*}
Here $\tau_v>0$ controls temperature. The set $\mathcal{N}_{\mathrm{vid}}$ contains in-batch videos with different demonstration and action identities. Other-video stage negatives follow the same mask, while distinct stages within an execution remain negatives.

\myPara{Stage-Level Gated Contrast.}
To avoid cross-phase mixing, AGVI further contrasts only stage-consistent pairs. For stage $k$, the demonstration prototype $\mu_k$ and the aligned candidate feature $\tilde h_v(k)$ form a positive pair, while features from other stages and other videos provide negatives
\begin{equation}
\ell_k
=
-\log
\frac{
\exp(\mathrm{sim}(\mu_k,\tilde h_v(k))/\tau_s)
}{
\sum_{z\in\{\tilde h_v(k)\}\cup\mathcal{N}_k}
\exp(\mathrm{sim}(\mu_k,z)/\tau_s)
},
\end{equation}
Here the stage-level negative set is given by
\begin{equation*}
\mathcal{N}_k=
\{\tilde h_v(k')\,|\,k'\ne k\}
\cup
\{\text{stage features from other videos}\}.
\end{equation*}
Since the SSC posterior can be uncertain, we compute a correspondence confidence score for each stage
\begin{equation}
\rho_k
=
1-
\frac{
H(A[k,\cdot])
}{
\log T_v
},
\qquad
\rho_k\in[0,1],
\end{equation}
where $H(\cdot)$ is Shannon entropy computed with $\varepsilon$ for stability. Entropy-based concentration serves as a reliability proxy. We detach $A$ only when computing $\rho_k$, preventing the contrastive loss from directly sharpening the posterior to increase its own weight. Gradients still flow through $A$ in stage aggregation. Confidence weights affect contrastive learning, while scoring retains every aligned stage. A long stage with a diffuse posterior can thus receive less contrastive weight while its features remain available to the scoring head.

With a symmetric counterpart $\ell_k^{\mathrm{sym}}$ that swaps the anchor and positive, the stage-level AGVI loss is
\begin{equation}
\mathcal{L}_{\mathrm{stage}}
=
\frac{1}{K}
\sum_{k=1}^{K}
\rho_k
\big(\ell_k+\ell_k^{\mathrm{sym}}\big).
\end{equation}
The full AGVI objective sums the two contrastive terms
\begin{equation} \label{eq:agvi}
\mathcal{L}_{\mathrm{AGVI}}
=
\mathcal{L}_{\mathrm{vid}}
+
\mathcal{L}_{\mathrm{stage}}.
\end{equation}
AGVI thus couples video-level consistency with stage invariance weighted by correspondence confidence.

\myPara{Training and Inference.}
The projection, stage-discovery, and scoring heads are trained jointly with the backbone frozen. At inference, FtP constructs stage prototypes, computes SSC-aligned features, and scores the execution. The contrastive branch is used only during training.

\section{Experiments}

\myPara{Datasets.}
We evaluate on \textit{EgoExoLearn}~\cite{huang2024egoexolearn} for pairwise egocentric ranking and \textit{EgoExo-Fitness}~\cite{li2024egoexo} for reference-guided skill assessment. EgoExoLearn provides 78,000 annotated action segments with synchronized ego/exo views and gaze data. EgoExo-Fitness contains 1,276 cross-view videos across 86 action categories, with two-level annotations covering 6,131 single actions.

\myPara{Metrics.}
Following the benchmark protocols~\cite{huang2024egoexolearn,li2024egoexo}, we report ranking accuracy on EgoExoLearn and assessment accuracy on EgoExo-Fitness. These measure the fraction of correctly predicted pairwise preferences and quality labels, respectively.

\begin{table}[t]
    \centering
    \begingroup
    \small %
    \setlength{\tabcolsep}{3pt}
    \begin{tabular*}{\linewidth}{@{\extracolsep{\fill}}ccrrrrr@{}}
    \toprule
    \textbf{Exo} & \textbf{Gaze} & \textbf{Egg} & \textbf{Peel.} & \textbf{Stir.} & \textbf{Cut.} & \textbf{Avg.} \\
    \midrule
    \multicolumn{7}{@{}l@{}}{Who’s Better~\cite{doughty2018s}} \\
    \xmark & \xmark & 0.7479 & 0.7598 & 0.7754 & 0.7685 & 0.7629 \\
    \xmark & \cmark & 0.7791 & 0.7670 & 0.7913 & 0.7702 & 0.7769 \\
    \midrule[0.3pt]
    \multicolumn{7}{@{}l@{}}{RAAN~\cite{doughty2019pros}} \\
    \xmark & \xmark & 0.7845 & 0.7852 & 0.8253 & 0.7909 & 0.7965 \\
    \xmark & \cmark & 0.8208 & 0.7937 & 0.8392 & 0.7936 & 0.8118 \\
    \midrule[0.3pt]
    \multicolumn{7}{@{}l@{}}{RAAN + RN~\cite{huang2024egoexolearn}} \\
    \cmark & \xmark & 0.7792 & 0.7709 & 0.8154 & 0.7826 & 0.7870 \\
    \cmark & \cmark & 0.8214 & 0.7932 & 0.8351 & 0.7944 & 0.8110 \\
    \midrule[0.3pt]
    \multicolumn{7}{@{}l@{}}{RAAN + TL~\cite{huang2024egoexolearn}} \\
    \cmark & \xmark & 0.7881 & 0.7946 & 0.8250 & 0.7873 & 0.7988 \\
    \cmark & \cmark & 0.8216 & 0.7959 & 0.8405 & 0.7929 & 0.8127 \\
    \midrule[0.3pt]
    \multicolumn{7}{@{}l@{}}{PHI~\cite{zhou2025phi}} \\
    \xmark & \xmark & 0.7677 & 0.7554 & 0.7308 & 0.7832 & 0.7593 \\
    \cmark & \xmark & 0.7899 & 0.7893 & 0.7965 & 0.7748 & 0.7876 \\
    \cmark & \cmark & 0.7923 & 0.8086 & 0.8352 & 0.8148 & 0.8127 \\
    \midrule[0.3pt]
    \multicolumn{7}{@{}l@{}}{UIL-AQA~\cite{dong2026uila}} \\
    \xmark & \xmark & 0.7882 & 0.7693 & 0.7748 & 0.7967 & 0.7823 \\
    \cmark & \xmark & 0.8192 & 0.7809 & 0.8504 & 0.8013 & 0.8129 \\
    \cmark & \cmark & 0.8086 & 0.8106 & 0.8433 & 0.8630 & 0.8314 \\
    \midrule
    \multicolumn{7}{@{}l@{}}{FtP (Ours)} \\
    \xmark & \xmark & 0.9619 & 0.9641 & 0.9591 & 0.9103 & 0.9489 \\
    \cmark & \xmark & 0.9671 & 0.9544 & 0.9607 & \cellcolor{cyan!10}0.9341 & 0.9541 \\
    \cmark & \cmark & \cellcolor{cyan!10}0.9755 & \cellcolor{cyan!10}0.9816 & \cellcolor{cyan!10}0.9886 & 0.9178 & \cellcolor{cyan!10}0.9659 \\
    \bottomrule
    \end{tabular*}
    \endgroup
    \caption{Results on EgoExoLearn. The best are highlighted.}
    \label{tab:egoexolearn-sota}
\end{table}

\begin{figure}[t]
    \begingroup
        \phantomsubcaption\label{fig:abl-a}
        \phantomsubcaption\label{fig:abl-b}
    \endgroup
    \centering
    \includegraphics[width=\linewidth]{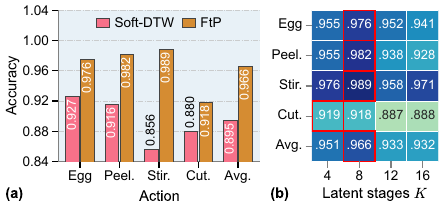}
    \par
    \caption{
    Ablation results on EgoExoLearn.
    (a) FtP consistently outperforms Soft-DTW across all actions and on average.
    (b) Sensitivity to the number of latent stages $K$.
    }
    \label{fig:abl}
\end{figure}

\myPara{Implementation Details.}
A two-layer head projects the frozen I3D features used by prior baselines~\cite{huang2024egoexolearn,li2024egoexo}. When available, gaze features are concatenated with clip features before projection. SSC uses temperature $\tau=0.20$, stage-order weight $\lambda_{\text{ord}}=0.5$, and log-domain posterior computation with $\epsilon=10^{-8}$. We share $K$ across actions and examine its sensitivity in \cref{fig:abl-b}. The ranking objective combines pairwise logistic loss, negative-entropy regularization ($\lambda_{\text{reg}}=10^{-3}$), and AGVI ($\lambda_{\text{AGVI}}=1.0$). We train for 50 epochs with AdamW, using a learning rate of $10^{-3}$, weight decay of 0.05, cosine decay, and 5 warm-up epochs. Training uses mixed precision, gradient clipping at 1.0, and class-stratified batches of 48 with temporal jitter of $\pm2$ frames on a single RTX 4090.

\myPara{Benchmark Settings.}
For reference-guided ranking, SSC aligns each egocentric candidate to the same exocentric demonstration. In the no-exo setting, exocentric videos are excluded during both training and testing. SSC instead aligns stages between the two egocentric candidates, and AGVI operates on their matched stages. For EgoExo-Fitness, each sample contains one demonstration and one learner execution. The scoring head predicts a quality probability, trained with binary cross-entropy in place of the ranking loss and thresholded at 0.5. SSC and both auxiliary objectives are retained for reference-guided quality prediction.

\subsection{Comparisons with State-of-the-Arts} 

\myPara{Assessment.}
\cref{tab:egoexolearn-sota,tab:egoexo-fitness-sota} compare methods under official splits and shared preprocessing, with matched exocentric and gaze inputs. FtP achieves the best average accuracy in each EgoExoLearn setting, reaching 96.59\% with both cues, a 16.18\% relative gain over UIL-AQA. On EgoExo-Fitness, it reaches 92.60\%, a 3.04\% relative gain over reference-guided PHI. These matched comparisons support the joint correspondence and cross-view learning design across both tasks.

\myPara{Backbone Features.}
We evaluate VideoMAE-V2 features under the same training budget. FtP reaches 85.05\% average accuracy on EgoExoLearn, compared with 83.16\% for adapted UIL-AQA. It also outperforms adapted PHI and ranks first on all four actions. The ranking advantage is therefore retained with a Transformer backbone.

\begin{table}[t]
    \centering
    \begingroup
    \small %
    \setlength{\tabcolsep}{2pt}
    \begin{tabular*}{\linewidth}{@{\extracolsep{\fill}}lcrrrr@{}}
    \toprule
    \textbf{Method} & \textbf{Exo} & \textbf{Acc.} & \textbf{Params.} & \textbf{FLOPs} & \textbf{Inference} \\
    \midrule
    Who's Better & \xmark & 0.7780 & 0.1971 M & 0.0002 G & 0.125 ms \\
    RAAN & \xmark & 0.7013 & 0.5921 M & 0.0059 G & 0.586 ms \\
    RAAN + TL & \cmark & 0.6997 & 0.5921 M & 0.0059 G & 0.526 ms \\
    RAAN + RN & \cmark & 0.6650 & 0.5921 M & 0.0118 G & 0.556 ms \\
    \midrule
    PHI & \cmark & 0.8987 & 16.8074 M & 0.0412 G & 1.532 ms \\
    PHI & \xmark & 0.8819 & 16.8074 M & 0.0412 G & 1.553 ms \\
    UIL-AQA & \cmark & 0.8777 & 14.7251 M & 0.0526 G & 2.053 ms \\
    UIL-AQA & \xmark & 0.8822 & 14.7174 M & 0.0526 G & 1.838 ms \\
    \midrule
    FtP (Ours) & \cmark & \cellcolor{cyan!10}0.9260 & 2.7631 M & 0.0040 G & 0.268 ms \\
    \bottomrule
    \end{tabular*}
    \endgroup
    \caption{Accuracy and efficiency on EgoExo-Fitness.}
    \label{tab:egoexo-fitness-sota}
\end{table}

\myPara{Computation.}
The costs in \cref{tab:egoexo-fitness-sota,tab:computation} cover the feature-level assessment network, excluding frozen backbone extraction. On EgoExo-Fitness, FtP uses fewer parameters and runs about 5--8$\times$ faster than PHI and UIL-AQA with higher accuracy. On EgoExoLearn, FtP$^{\dagger}$ and FtP$^{\ddagger}$ reduce the projection width from 256 to 64 and 32 while retaining SSC and AGVI. Both cut parameters by over 90\% and still outperform RAAN+TL. Latency decreases less because SSC retains its ordered forward--backward computation.

\begin{table}[t]
    \centering
    \begingroup
    \small %
    \setlength{\tabcolsep}{2pt}
\begin{tabular*}{\linewidth}{@{\extracolsep{\fill}}lcrrr@{}}
\toprule
\textbf{Method} & \textbf{Avg. Acc.} & \textbf{Params.} & \textbf{FLOPs} & \textbf{Inference} \\
\midrule
    RAAN + TL & 0.8127 & 0.5263 M & 0.0040 G & 0.433 ms \\
\midrule
    FtP & \cellcolor{cyan!10}0.9659 & 5.8503 M & 0.0568 G & 0.954 ms \\
    FtP$^{\dagger}$ ($d'=64$) & 0.9183 & 0.4832 M & 0.0047 G & 0.947 ms \\
    FtP$^{\ddagger}$ ($d'=32$) & 0.9052 & 0.2299 M & 0.0023 G & 0.653 ms \\
\bottomrule
\end{tabular*}
    \endgroup
    \caption{Accuracy and efficiency on EgoExoLearn.}
    \label{tab:computation}
\end{table}

\begin{table}[!t]
    \centering
    \begingroup
    \small %
    \setlength{\tabcolsep}{1.5pt}
    \begin{tabular*}{\linewidth}{@{\extracolsep{\fill}}ccccrrrrr@{}}
    \toprule
    \textbf{Exo} & \textbf{Gaze} & \textbf{SSC} & \textbf{AGVI} & \textbf{Egg} & \textbf{Peel.} & \textbf{Stir.} & \textbf{Cut.} & \textbf{Avg.} \\
    \midrule
    \cmark & \cmark & \cmark & \cmark & \cellcolor{cyan!10}0.9755 & \cellcolor{cyan!10}0.9816 & \cellcolor{cyan!10}0.9886 & 0.9178 & \cellcolor{cyan!10}0.9659 \\
    \midrule
    \xmark & \xmark & \cmark & \cmark & 0.9619 & 0.9641 & 0.9591 & 0.9103 & 0.9489 \\
    \cmark & \xmark & \cmark & \cmark & 0.9671 & 0.9544 & 0.9607 & \cellcolor{cyan!10}0.9341 & 0.9541 \\
    \cmark & \cmark & \xmark & \cmark & 0.9479 & 0.8993 & 0.9677 & 0.9301 & 0.9362 \\
    \cmark & \xmark & \xmark & \cmark & 0.9238 & 0.8812 & 0.9596 & 0.9145 & 0.9198 \\
    \xmark & \xmark & \xmark & \cmark & 0.9136 & 0.8670 & 0.9638 & 0.9286 & 0.9182 \\
    \cmark & \cmark & \cmark & \xmark & 0.9575 & 0.9279 & 0.9631 & 0.9335 & 0.9455 \\
    \cmark & \xmark & \cmark & \xmark & 0.9126 & 0.8894 & 0.9638 & 0.9228 & 0.9222 \\
    \xmark & \xmark & \cmark & \xmark & 0.9048 & 0.8904 & 0.9529 & 0.9313 & 0.9199 \\
    \bottomrule
    \end{tabular*}
    \endgroup
    \caption{Main ablation results on EgoExoLearn.}
    \label{tab:egoexolearn-ablation}
\end{table}

\subsection{Ablation Study}
\cref{tab:egoexolearn-ablation} shows that removing SSC or AGVI lowers average accuracy across all input settings. Without gaze, removing SSC lowers accuracy from 95.41\% to 91.98\%. Both components also help without an exocentric reference, supporting stage matching and representation learning between egocentric executions. Reference guidance also helps without gaze, raising average accuracy from 94.89\% to 95.41\%. Restoring the reference and gaze further reduces the full model's error rate by about one third, showing their additional value.

\myPara{Effect of Confidence Weighting.}
To isolate gating from the contrastive objective, we retain both AGVI terms and set all stage weights to $\rho_k=1$. Average accuracy falls from 96.59\% to 94.78\%, close to the 94.55\% obtained without AGVI. The ungated variant retains the stage-matched positives and video-level contrast, so this comparison directly supports weighting stage contrast by correspondence confidence.

\myPara{Effect of Posterior Regularization.}
Removing the negative-entropy regularizer gives 96.22\% average accuracy, slightly below the full model. This weak term encourages smoother posteriors and discourages saturated confidence weights, complementing the stage-order prior and ranking objective.

\myPara{Effect of Correspondence-Aware Alignment.}
\cref{fig:abl-a} compares FtP with Soft-DTW~\cite{cuturi2017soft}, which replaces SSC without AGVI. FtP outperforms this sequence-alignment baseline on every action, with average accuracy increasing from 89.47\% to 96.59\%. Soft-DTW estimates clip-to-clip correspondences, whereas SSC uses demonstration-conditioned stage anchors and reuses its posterior to weight stage-level AGVI learning.

\myPara{Effect of the Number of Latent Stages.}
\cref{fig:abl-b} varies the number of latent stages $K$. Average accuracy peaks at $K=8$, with coarser and finer partitions performing less well. This favors a moderate stage granularity for the evaluated actions. We use the same $K=8$ throughout, without selecting a separate stage count for each action.

\subsection{Quantitative and Qualitative Results}

\myPara{Temporal Asynchrony.}
\cref{fig:temporal_comparison} compares sampling-rate proxies between correct and incorrect predictions before and after FtP. In Egg Cracking, both the difference and ratio become non-significant under MWU. We also compare rank-based effect sizes using the same pairs with valid predictions from both models. The pacing-ratio effect is smaller in every action, with absolute Cliff's $\delta$ decreasing from $.313$ to $.143$ in Peeling. Absolute Cliff's $\delta$ measures group separation. The smaller magnitude supports weaker pacing-related error associations on matched pairs alongside the significance tests.

\myPara{Viewpoint Inconsistency.}
\cref{fig:view_comparison} compares axis-wise viewpoint offsets between correct and incorrect predictions. In Egg Cracking, the $\Delta y$ and $\Delta z$ associations become non-significant under both tests after FtP. On common valid pairs, Peeling's $\Delta x$ effect also decreases, with absolute Cliff's $\delta$ falling from $.235$ to $.173$. These axis-dependent changes are consistent with using correspondence confidence to guide stage-level cross-view representation learning.

\begin{figure}[t]
    \begingroup
        \phantomsubcaption\label{fig:tsne_feature-a}
        \phantomsubcaption\label{fig:tsne_feature-b}
    \endgroup
    \centering
    \includegraphics[width=\linewidth]{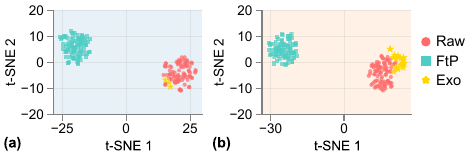}
    \par
    \caption{2D t-SNE on (a) Egg Cracking and (b) Peeling. FtP-refined and raw ego features form distinct clusters.}
    \label{fig:tsne_feature}
\end{figure}

\myPara{Feature Visualization.}
\cref{fig:tsne_feature} visualizes raw and FtP-refined ego features for Egg Cracking and Peeling. The refined features form compact clusters distinct from the raw features, illustrating the representation change used for ranking.

\begin{figure}[t]
    \begingroup
        \phantomsubcaption\label{fig:case_study-a}
        \phantomsubcaption\label{fig:case_study-b}
        \phantomsubcaption\label{fig:case_study-c}
    \endgroup
    \centering
    \begingroup
    \sffamily\fontsize{7.5}{8.8}\selectfont
    \newcommand{\selectedcaseframes}[1]{%
        \includegraphics[width=.333333\linewidth,clip,trim=0 0 480 0]{#1}%
        \includegraphics[width=.333333\linewidth,clip,trim=240 0 240 0]{#1}%
        \includegraphics[width=.333333\linewidth,clip,trim=480 0 0 0]{#1}%
    }
    \newcommand{\casepair}[2]{%
        \noindent\begin{minipage}[t]{.49\linewidth}
            \centering\selectedcaseframes{#1}
        \end{minipage}\hfill
        \begin{minipage}[t]{.49\linewidth}
            \centering\selectedcaseframes{#2}
        \end{minipage}\par
    }
    \newcommand{\casepredictions}[6]{%
        \noindent(#1)\quad FtP #4\ \textcolor{blue!65!black}{#2}/\textcolor{orange!70!black}{#3}\qquad RAAN \xmark\ \textcolor{blue!65!black}{#5}/\textcolor{orange!70!black}{#6}\par
    }
    \noindent\makebox[.49\linewidth]{\textcolor{blue!65!black}{Action 1}}\hfill
    \makebox[.49\linewidth]{\textcolor{orange!70!black}{Action 2}}\par
    \casepair{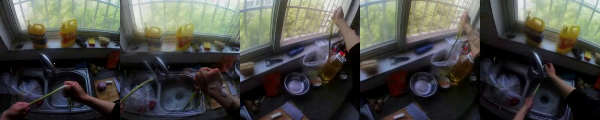}{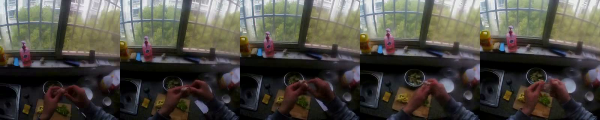}
    \casepredictions{a}{0.729}{0.271}{\cmark}{0.183}{0.817}\smallskip
    \casepair{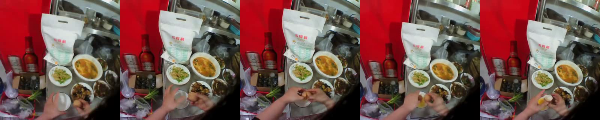}{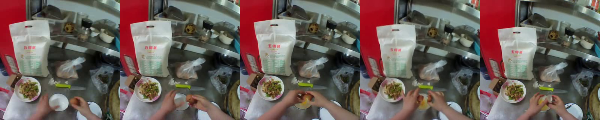}
    \casepredictions{b}{0.356}{0.644}{\cmark}{0.769}{0.231}\smallskip
    \casepair{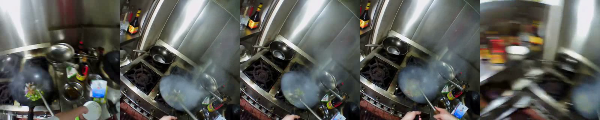}{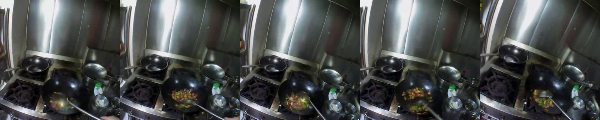}
    \casepredictions{c}{0.344}{0.656}{\xmark}{0.164}{0.836}
    \endgroup
    \par
    \caption{Case studies on (a) Egg Cracking, (b) Peeling, and (c) Stir-fry. Probabilities are ordered as Action~1/2. \cmark/\xmark\ denote correct/incorrect predictions.}
    \label{fig:case_study}
\end{figure}

\myPara{Case Study.}
\cref{fig:case_study} compares FtP with RAAN~\cite{huang2024assessing} on representative execution pairs. FtP correctly selects Action~1 in \cref{fig:case_study-a} and Action~2 in \cref{fig:case_study-b}, while RAAN reverses both preferences. Both methods miss the preferred Action~1 in \cref{fig:case_study-c}, where motion blur and occlusion obscure the execution details needed for skill comparison.

\section{Conclusion}
FtP couples demonstration-conditioned stage alignment with alignment-gated cross-view learning for reference-guided skill assessment. SSC estimates stage-to-clip posteriors, which AGVI uses to enforce view invariance at confident correspondences. Experiments on ego--exo ranking and assessment show consistent gains over state-of-the-art methods, favorable efficiency, and weaker temporal/viewpoint error associations. FtP currently relies on pre-extracted features and a single demonstration. Future work may explore joint feature learning, multiple references, and more flexible correspondence modeling for open-world instructional scenarios.

\clearpage
\noindent\begin{minipage}{\linewidth}
\section*{Acknowledgments}
This work was supported in part by the National Natural Science Foundation of China under Grant 62406160 and Grant 62595773, in part by Beijing Natural Science Foundation under Grant L247011, in part by Beijing Nova Program under Grant 202604841279, in part by Beijing Major Science and Technology Project under Grant Z251100008425003, in part by China Postdoctoral Science Foundation under Grant 2025M781489, and in part by its Postdoctoral Fellowship Program under Grant GZC20260911.
\end{minipage}

\FloatBarrier

\clearpage
\appendix
\raggedbottom
\setcounter{figure}{0}
\setcounter{table}{0}
\setcounter{equation}{0}
\setcounter{algocf}{0}
\renewcommand{\theHfigure}{appendix.\arabic{figure}}
\renewcommand{\theHtable}{appendix.\arabic{table}}
\renewcommand{\theHequation}{appendix.\arabic{equation}}
\renewcommand{\thefigure}{S\arabic{figure}}
\renewcommand{\thetable}{S\arabic{table}}
\renewcommand{\theequation}{S\arabic{equation}}
\renewcommand{\thealgocf}{S\arabic{algocf}}
\section*{Appendices}

\begingroup
\noindent\makebox[\linewidth]{\textbf{Contents}\hfill\textbf{Page}}\par
\smallskip
\noindent\makebox[\linewidth]{\ref{app:broader}\quad Broader Applications and Task Setting\dotfill\pageref{app:broader}}\par
\noindent\makebox[\linewidth]{\ref{app:training}\quad Training Procedure of FtP\dotfill\pageref{app:training}}\par
\noindent\makebox[\linewidth]{\ref{app:statistics}\quad Statistical Analysis of Bias Proxies\dotfill\pageref{app:statistics}}\par
\noindent\makebox[\linewidth]{\ref{app:ablation}\quad Additional Ablation on EgoExo-Fitness\dotfill\pageref{app:ablation}}\par
\noindent\makebox[\linewidth]{\ref{app:continual}\quad Continual Adaptation Experiments\dotfill\pageref{app:continual}}\par
\noindent\makebox[\linewidth]{\ref{app:visualizations}\quad Complete Diagnostic Visualizations\dotfill\pageref{app:visualizations}}\par
\noindent\makebox[\linewidth]{\ref{app:additional-results}\quad Additional Experimental Results\dotfill\pageref{app:additional-results}}\par
\noindent\makebox[\linewidth]{\ref{app:discussion}\quad Additional Discussion\dotfill\pageref{app:discussion}}\par
\endgroup

\section{Broader Applications and Task Setting}
\label{app:broader}

\begin{figure*}[t]
\begingroup
    \phantomsubcaption\label{fig:teaser-a}
    \phantomsubcaption\label{fig:teaser-b}
    \phantomsubcaption\label{fig:teaser-c}
\endgroup
    \centering
\includegraphics[width=0.95\textwidth,clip,trim=0 110 0 110]{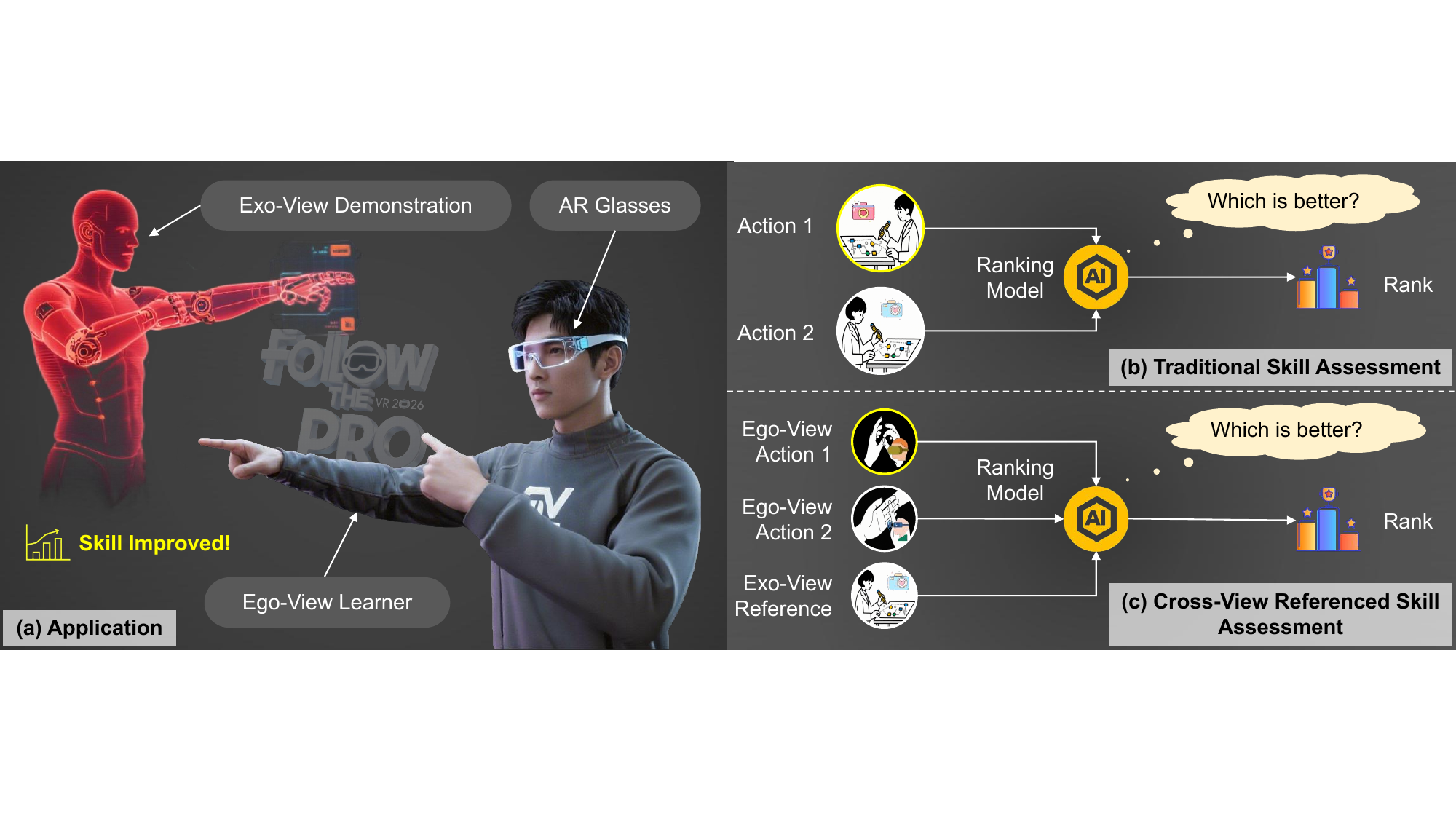}
    \par
\caption{
Broader applications and task setting.
\subref*{fig:teaser-a} FtP can support embodied training scenarios where a learner follows an exocentric expert demonstration through egocentric sensing.
\subref*{fig:teaser-b} Conventional skill assessment mainly compares executions within the same view.
\subref*{fig:teaser-c} Reference-guided ego--exo ranking compares two egocentric candidates conditioned on an exocentric demonstration, requiring both procedural correspondence and cross-view robustness.
}
\label{fig:teaser}
\end{figure*}

\cref{fig:teaser} illustrates the broader application scenario of FtP. Reference-guided skill assessment can support embodied training systems where a learner follows an expert demonstration and receives feedback from egocentric observations. Such a setting is relevant to AR-assisted coaching, rehabilitation, fitness training, and procedural skill learning. Unlike conventional same-view skill assessment, FtP targets a more practical ego--exo setting: the expert demonstration is usually observed from an exocentric view, while the learner execution is captured from the learner's egocentric perspective. This naturally requires both stage-level procedural correspondence and cross-view robustness.

\section{Training Procedure of FtP}
\label{app:training}

\cref{algo:training} summarizes the training procedure of FtP. Given a training triplet $(v^{x},v^{1},v^{2},c)$, where $v^{x}$ is the exocentric demonstration and $(v^{1},v^{2})$ are two egocentric candidate executions, FtP first extracts frozen clip-level features and projects them into a shared embedding space. The projected demonstration features are passed through the stage head $g$ to obtain soft stage memberships $Z_x$. These memberships are then used to pool the demonstration clips into $K$ latent stage prototypes $\mu_{1:K}$, which serve as demonstration-conditioned anchors for subsequent correspondence estimation.

For each candidate execution $v\in\{v^{1},v^{2}\}$, SSC computes similarities between the demonstration stage prototypes and the candidate clip features. These similarities are combined with a weak order prior to form node weights on a stage-to-clip lattice. FtP then applies forward--backward marginalization over all valid ordered paths to obtain the soft stage-correspondence posterior $A$. Compared with hard alignment, this marginalization avoids committing to a single path and is more robust to local timing shifts and ambiguous stage boundaries. The posterior $A$ is used to aggregate candidate clip features into stage-consistent representations $\tilde H_v$, which are later scored by the ranking network.

The same posterior also provides reliability signals for AGVI. Specifically, the row entropy of $A$ is converted into a confidence score $\rho_k$ for each stage. AGVI uses these confidences to weight stage-level contrastive learning, so that cross-view invariance is enforced mainly at high-confidence stage correspondences. We stop gradients through $A$ when computing the confidence weights, preventing the contrastive loss from trivially sharpening or distorting the correspondence posterior. A video-level contrastive term also encourages global ego--exo feature consistency.

The final objective combines three terms: the pairwise ranking loss for skill comparison, the posterior regularization loss for stabilizing stage correspondences, and the AGVI loss for alignment-gated cross-view learning. During training, SSC and AGVI jointly shape the feature space: SSC produces stage-consistent features for comparison, while AGVI regularizes the representation only where the estimated correspondences are reliable. During inference, AGVI is not used; FtP only computes SSC-based aligned features and feeds them into the scoring network, so the contrastive branch introduces no additional test-time cost.

\begin{algorithm}[!h]
\caption{Training Procedure of FtP}
\label{algo:training}
\KwIn{Triplets $(v^{x},v^{1},v^{2},c)$}
\KwOut{Projection head $\phi$, stage head $g$, ranking network $\psi$}
\For{each mini-batch}{
  Sample clips from the demonstration $v^{x}$ and candidates $v^{1},v^{2}$\;
  Extract frozen clip-level features and project them with $\phi$ to obtain $h_v(u)$\;
  Compute demonstration stage memberships $Z_x$ with $g(h_{v^x})$\;
  Pool demonstration clips with $Z_x$ to obtain stage prototypes $\mu_{1:K}$\;
  \For{$v \in \{v^{1},v^{2}\}$}{
    Compute stage-to-clip similarities between $\mu_{1:K}$ and $h_v$\;
    Combine similarities with the weak order prior to obtain lattice weights $w$\;
    Run forward--backward marginalization over valid ordered paths to obtain SSC posterior $A$\;
    Aggregate candidate clips with $A$ to obtain stage-consistent features $\tilde H_v$\;
    Compute stage confidence $\rho_{1:K}$ from row entropy of $A$ with stop-gradient\;
  }
  Score $\tilde H_{v^{1}}$ and $\tilde H_{v^{2}}$ with $\psi$ and compute $\mathcal{L}_{\mathrm{rank}}$\;
  Compute $\mathcal{L}_{\mathrm{AGVI}}$ using video-level contrast and confidence-weighted stage-level contrast\;
  Compute posterior regularization $\mathcal{L}_{\mathrm{reg}}$\;
  Update parameters with
  $\mathcal{L}=\mathcal{L}_{\mathrm{rank}}
  +\lambda_{\mathrm{AGVI}}\mathcal{L}_{\mathrm{AGVI}}
  +\lambda_{\mathrm{reg}}\mathcal{L}_{\mathrm{reg}}$\;
}
\end{algorithm}

\section{Statistical Analysis of Bias Proxies}
\label{app:statistics}

We expand the empirical analysis in \cref{sec:preliminary_analysis} and the before/after comparisons in \cref{fig:temporal_comparison,fig:view_comparison} to all four actions. \cref{tab:temporal_async_pvals,tab:view_bias_pvals} compare proxy distributions between correct and incorrect predictions separately before and after FtP. MWU provides a rank-based comparison, while Welch's $t$-test compares group means without assuming equal variances. We use $p<.05$ as the nominal significance threshold and report both tests to distinguish consistent findings from test-dependent changes in proxy distributions.

\myPara{Temporal Associations Before FtP.}
Both sampling-rate proxies differ significantly between correct and incorrect predictions in Egg Cracking and Peeling under both tests. Stir-fry shows a more selective pattern: its ratio is significant ($p_{\mathrm{MWU}}=1.95\times10^{-6}$, $p_{\mathrm{Welch}}=6.39\times10^{-4}$), whereas its difference proxy is not ($p_{\mathrm{MWU}}=.309$, $p_{\mathrm{Welch}}=.390$). For Cutting, the ratio is significant under MWU ($8.84\times10^{-4}$) but not Welch ($.280$), and the difference proxy is non-significant under both tests. These findings support pacing-related error associations after uniform resampling, without implying that larger mismatches universally cause more errors. The pattern depends on the action, proxy, and test.

\myPara{Temporal Associations After FtP.}
In Egg Cracking, the MWU $p$-values increase from $.0321$ to $.0829$ for the difference and from $.0175$ to $.397$ for the ratio, matching the disappearance of stars in \cref{fig:temporal_comparison}. However, Welch remains nominally significant for both proxies ($.0448$ and $.0453$). Peeling's ratio remains significant despite a higher MWU $p$-value ($5.10\times10^{-12}$ to $.00456$), and its difference proxy remains significant under both tests. Stir-fry's ratio also remains significant ($p_{\mathrm{MWU}}=.00597$, $p_{\mathrm{Welch}}=.0309$). Cutting is an exception to a uniform reduction: its ratio has a higher MWU $p$-value ($8.84\times10^{-4}$ to $.0144$), but becomes significant under Welch ($.280$ to $.00248$). Thus, the evidence supports selective changes in pacing-related associations rather than their complete removal across all four actions.

\myPara{Viewpoint Associations Before FtP.}
Egg Cracking shows significant differences along $\Delta y$ and $\Delta z$ under both tests, with Welch $p$-values of $.00971$ and $.0244$, while $\Delta x$ is non-significant. Peeling instead shows a significant association only along $\Delta x$ ($p_{\mathrm{Welch}}=4.39\times10^{-7}$). These contrasting axes directly support the action-dependent pattern illustrated in \cref{fig:view_comparison}. Stir-fry's $\Delta z$ result is borderline and test-dependent ($p_{\mathrm{Welch}}=.0455$ versus $p_{\mathrm{MWU}}=.0507$), while Cutting shows no significant axis under either test. This heterogeneity motivates selective cross-view regularization.

\myPara{Viewpoint Associations After FtP.}
Egg Cracking's $\Delta y$ and $\Delta z$ associations become non-significant under both tests, with Welch $p$-values increasing to $.470$ and $.211$. Stir-fry's borderline $\Delta z$ association also becomes non-significant ($p_{\mathrm{Welch}}=.166$). Peeling retains a significant $\Delta x$ association ($p_{\mathrm{MWU}}=5.65\times10^{-4}$, $p_{\mathrm{Welch}}=.00115$), despite higher $p$-values than before FtP. Cutting remains non-significant on all axes. These findings support the disappearance of several viewpoint-related associations in the main-text comparison, while identifying Peeling's $\Delta x$ as a residual association despite the reductions observed on other axes.

\myPara{Group Sizes and Effect Magnitudes.}
To complement the significance tests, \cref{tab:bias_effect_sizes} reports correct/incorrect counts and rank-based effect sizes on pairs with valid predictions from both models. We match ordered video-pair identities and exclude nine Egg Cracking pairs and 43 Cutting pairs without FtP predictions from both models' summaries. No missing prediction is imputed. Thus, this additional analysis uses a common cohort, whereas \cref{tab:temporal_async_pvals,tab:view_bias_pvals} retain the original per-model cohorts. These diagnostic counts are separate from the benchmark accuracy results. For proxy $q$, Cliff's $\delta=P(q_I>q_C)-P(q_I<q_C)$ compares incorrect ($I$) and correct ($C$) groups, with ties contributing zero. Its absolute value measures rank separation between groups.

The pacing-ratio $|\delta|$ decreases from $.097$ to $.054$ in Egg Cracking, $.313$ to $.143$ in Peeling, $.177$ to $.167$ in Stir-fry, and $.061$ to $.047$ in Cutting. Thus, the ratio result is supported by smaller effect magnitudes as well as the higher MWU $p$-values, with the smallest change occurring in Stir-fry. Peeling illustrates why residual significance need not imply unchanged separation: its ratio remains significant, but $|\delta|$ is less than half its baseline value. For viewpoint offsets, Egg Cracking's $\Delta y$ and $\Delta z$ and Peeling's $\Delta x$ also show smaller $|\delta|$. The difference proxy and other viewpoint axes do not show a uniform decrease, so the effect-size evidence supports specific proxies rather than a blanket reduction of all temporal and spatial proxy measures.

\myPara{Pacing, Skill, and Interpretation.}
Duration differences can reflect genuine execution-quality cues, including hesitation, pauses, or incomplete steps. An association between pacing and prediction correctness therefore does not by itself identify an irrelevant shortcut. The main-text motivation is to compare executions at corresponding stages while retaining task-relevant temporal evidence. The reduction in pacing-ratio separation is consistent with this goal, and the axis-dependent viewpoint results motivate applying cross-view constraints selectively through the correspondence posterior. The component ablations provide separate evidence for the distinct contributions of SSC and AGVI.

The reported significance tests are nominal per-comparison tests without a multiple-testing correction. Although the common cohort fixes pair identities, the correct/incorrect group memberships and sizes still change with the model. Consequently, changes in $p$-values alone do not quantify effect-size reductions, and the descriptive changes in $|\delta|$ do not establish causality. Together, the test results, group counts, and effect magnitudes support the main-text observations while retaining the residual associations and action-specific variation visible in the complete results.

\begin{table}[t]
    \centering
    \begingroup
    \small %
    \setlength{\tabcolsep}{2pt}
    \begin{tabular*}{\linewidth}{@{\extracolsep{\fill}}lrrrr@{}}
    \toprule
    \multirow{2.5}{*}{\textbf{Proxy}} & \multicolumn{2}{c}{\textbf{Before FtP}} & \multicolumn{2}{c}{\textbf{After FtP}} \\
    \cmidrule(lr){2-3}\cmidrule(lr){4-5}
    & {\boldmath$p_{\mathrm{MWU}}$} & {\boldmath$p_{\mathrm{Welch}}$} & {\boldmath$p_{\mathrm{MWU}}$} & {\boldmath$p_{\mathrm{Welch}}$} \\
    \midrule
    \multicolumn{5}{@{}l@{}}{Egg Cracking} \\
    diff & $3.21{\times}10^{-2}$ & $5.37{\times}10^{-3}$ & $8.29{\times}10^{-2}$ & $4.48{\times}10^{-2}$ \\
    ratio & $1.75{\times}10^{-2}$ & $1.50{\times}10^{-4}$ & $3.97{\times}10^{-1}$ & $4.53{\times}10^{-2}$ \\
    \midrule[0.3pt]
    \multicolumn{5}{@{}l@{}}{Peeling} \\
    diff & $6.66{\times}10^{-5}$ & $2.00{\times}10^{-3}$ & $7.81{\times}10^{-5}$ & $3.94{\times}10^{-3}$ \\
    ratio & $5.10{\times}10^{-12}$ & $6.57{\times}10^{-10}$ & $4.56{\times}10^{-3}$ & $1.54{\times}10^{-3}$ \\
    \midrule[0.3pt]
    \multicolumn{5}{@{}l@{}}{Stir-fry} \\
    diff & $3.09{\times}10^{-1}$ & $3.90{\times}10^{-1}$ & $4.73{\times}10^{-1}$ & $6.66{\times}10^{-1}$ \\
    ratio & $1.95{\times}10^{-6}$ & $6.39{\times}10^{-4}$ & $5.97{\times}10^{-3}$ & $3.09{\times}10^{-2}$ \\
    \midrule[0.3pt]
    \multicolumn{5}{@{}l@{}}{Cutting} \\
    diff & $4.16{\times}10^{-1}$ & $8.31{\times}10^{-1}$ & $3.61{\times}10^{-1}$ & $3.55{\times}10^{-1}$ \\
    ratio & $8.84{\times}10^{-4}$ & $2.80{\times}10^{-1}$ & $1.44{\times}10^{-2}$ & $2.48{\times}10^{-3}$ \\
    \bottomrule
    \end{tabular*}
    \endgroup
    \caption{Significance of pacing-mismatch proxies before and after FtP. $p_{\mathrm{MWU}}$ and $p_{\mathrm{Welch}}$ denote the $p$-values of the Mann--Whitney U test and Welch's $t$-test, respectively.}
    \label{tab:temporal_async_pvals}
\end{table}

\begin{table}[t]
    \centering
    \begingroup
    \small %
    \setlength{\tabcolsep}{2pt}
    \begin{tabular*}{\linewidth}{@{\extracolsep{\fill}}lrrrr@{}}
    \toprule
    \multirow{2.5}{*}{\textbf{Axis}} & \multicolumn{2}{c}{\textbf{Before FtP}} & \multicolumn{2}{c}{\textbf{After FtP}} \\
    \cmidrule(lr){2-3}\cmidrule(lr){4-5}
    & {\boldmath$p_{\mathrm{MWU}}$} & {\boldmath$p_{\mathrm{Welch}}$} & {\boldmath$p_{\mathrm{MWU}}$} & {\boldmath$p_{\mathrm{Welch}}$} \\
    \midrule
    \multicolumn{5}{@{}l@{}}{Egg Cracking} \\
    $x$ & $9.93{\times}10^{-1}$ & $8.76{\times}10^{-1}$ & $7.62{\times}10^{-1}$ & $9.47{\times}10^{-1}$ \\
    $y$ & $3.74{\times}10^{-2}$ & $9.71{\times}10^{-3}$ & $5.38{\times}10^{-1}$ & $4.70{\times}10^{-1}$ \\
    $z$ & $1.18{\times}10^{-2}$ & $2.44{\times}10^{-2}$ & $2.55{\times}10^{-1}$ & $2.11{\times}10^{-1}$ \\
    \midrule[0.3pt]
    \multicolumn{5}{@{}l@{}}{Peeling} \\
    $x$ & $2.13{\times}10^{-7}$ & $4.39{\times}10^{-7}$ & $5.65{\times}10^{-4}$ & $1.15{\times}10^{-3}$ \\
    $y$ & $7.44{\times}10^{-1}$ & $5.08{\times}10^{-1}$ & $7.99{\times}10^{-1}$ & $9.75{\times}10^{-1}$ \\
    $z$ & $1.05{\times}10^{-1}$ & $1.34{\times}10^{-1}$ & $1.90{\times}10^{-1}$ & $2.52{\times}10^{-1}$ \\
    \midrule[0.3pt]
    \multicolumn{5}{@{}l@{}}{Stir-fry} \\
    $x$ & $7.96{\times}10^{-1}$ & $8.19{\times}10^{-1}$ & $1.22{\times}10^{-1}$ & $2.21{\times}10^{-1}$ \\
    $y$ & $4.17{\times}10^{-1}$ & $3.62{\times}10^{-1}$ & $3.95{\times}10^{-1}$ & $4.93{\times}10^{-1}$ \\
    $z$ & $5.07{\times}10^{-2}$ & $4.55{\times}10^{-2}$ & $1.64{\times}10^{-1}$ & $1.66{\times}10^{-1}$ \\
    \midrule[0.3pt]
    \multicolumn{5}{@{}l@{}}{Cutting} \\
    $x$ & $1.89{\times}10^{-1}$ & $1.89{\times}10^{-1}$ & $5.44{\times}10^{-1}$ & $7.02{\times}10^{-1}$ \\
    $y$ & $1.10{\times}10^{-1}$ & $5.44{\times}10^{-2}$ & $3.88{\times}10^{-1}$ & $1.86{\times}10^{-1}$ \\
    $z$ & $9.04{\times}10^{-1}$ & $9.62{\times}10^{-1}$ & $4.60{\times}10^{-1}$ & $5.30{\times}10^{-1}$ \\
    \bottomrule
    \end{tabular*}
    \endgroup
    \caption{Significance of camera-position differences before and after FtP. $p_{\mathrm{MWU}}$ and $p_{\mathrm{Welch}}$ denote the $p$-values of the Mann--Whitney U test and Welch's $t$-test, respectively.}
    \label{tab:view_bias_pvals}
\end{table}

\begin{table}[t]
    \centering
    \begingroup
    \small %
    \setlength{\tabcolsep}{2pt}
    \begin{tabular*}{\linewidth}{@{\extracolsep{\fill}}lrrrrrrr@{}}
    \toprule
    \multirow{2.5}{*}{\textbf{Model}} & \multicolumn{2}{c}{\textbf{Pair Counts}} & \multicolumn{5}{c}{\textbf{Absolute Cliff's} {\boldmath$\delta$}} \\
    \cmidrule(lr){2-3}\cmidrule(lr){4-8}
    & \textbf{Correct} & \textbf{Incorrect} & \textbf{diff} & \textbf{ratio} & {\boldmath$\Delta x$} & {\boldmath$\Delta y$} & {\boldmath$\Delta z$} \\
    \midrule
    \multicolumn{8}{@{}l@{}}{Egg Cracking} \\
    Before & 900 & 241 & 0.090 & 0.097 & 0.001 & 0.096 & 0.103 \\
    After & 1053 & 88 & 0.111 & 0.054 & 0.019 & 0.040 & 0.073 \\
    \midrule[0.3pt]
    \multicolumn{8}{@{}l@{}}{Peeling} \\
    Before & 1069 & 192 & 0.181 & 0.313 & 0.235 & 0.015 & 0.073 \\
    After & 1111 & 150 & 0.198 & 0.143 & 0.173 & 0.013 & 0.066 \\
    \midrule[0.3pt]
    \multicolumn{8}{@{}l@{}}{Stir-fry} \\
    Before & 1648 & 284 & 0.038 & 0.177 & 0.010 & 0.030 & 0.073 \\
    After & 1837 & 95 & 0.044 & 0.167 & 0.094 & 0.052 & 0.085 \\
    \midrule[0.3pt]
    \multicolumn{8}{@{}l@{}}{Cutting} \\
    Before & 4878 & 1254 & 0.013 & 0.061 & 0.024 & 0.028 & 0.001 \\
    After & 5034 & 1098 & 0.018 & 0.047 & 0.012 & 0.017 & 0.014 \\
    \bottomrule
    \end{tabular*}
    \endgroup
    \caption{Correct/incorrect counts and absolute Cliff's $\delta$ on common valid pairs. Both models use the same pair identities within each action. Smaller values indicate less rank separation between correctness groups.}
    \label{tab:bias_effect_sizes}
\end{table}

\section{Additional Ablation on EgoExo-Fitness}
\label{app:ablation}

\cref{tab:egoexo-fitness-ablation} reports additional ablation results on EgoExo-Fitness. Removing SSC or AGVI consistently reduces accuracy, confirming that stage-level correspondence and alignment-gated view invariance provide complementary gains. Since all variants use the same feature setting and comparable inference pipeline, the improvements mainly come from the proposed correspondence and gating mechanisms rather than increased model capacity.

\begin{table}[t]
    \centering
    \begingroup
    \small %
    \setlength{\tabcolsep}{1.5pt}
    \begin{tabular*}{\linewidth}{@{\extracolsep{\fill}}cccrrrr@{}}
    \toprule
    \textbf{Exo} & \textbf{SSC} & \textbf{AGVI} & \textbf{Acc.} & \textbf{Params.} & \textbf{FLOPs} & \textbf{Inference} \\
    \midrule
    \cmark & \cmark & \cmark & \cellcolor{cyan!10}0.9260 & 2.7631 M & 0.0040 G & 0.2680 ms \\
    \midrule
    \cmark & \xmark & \cmark & 0.8990 & 2.7631 M & 0.0040 G & 0.2720 ms \\
    \cmark & \cmark & \xmark & 0.9017 & 2.7631 M & 0.0040 G & 0.2710 ms \\
    \xmark & \cmark & \cmark & 0.9089 & 2.7631 M & 0.0040 G & 0.3130 ms \\
    \cmark & \xmark & \xmark & 0.8984 & 2.7631 M & 0.0040 G & 0.2730 ms \\
    \xmark & \xmark & \cmark & 0.8855 & 2.7631 M & 0.0040 G & 0.2760 ms \\
    \xmark & \cmark & \xmark & 0.9053 & 2.7631 M & 0.0040 G & 0.5380 ms \\
    \xmark & \xmark & \xmark & 0.8793 & 2.7631 M & 0.0040 G & 0.5610 ms \\
    \bottomrule
    \end{tabular*}
    \endgroup
    \caption{Ablation on EgoExo-Fitness.}
    \label{tab:egoexo-fitness-ablation}
\end{table}

\section{Continual Adaptation Experiments}
\label{app:continual}

In practical skill training, new action categories may be introduced sequentially as users progress through different procedures. We therefore evaluate FtP under a continual adaptation setting, where the model learns action categories one by one without revisiting the full data of previous tasks.

\myPara{Setup.}
We evaluate four sequential tasks corresponding to \textit{Egg Cracking}, \textit{Peeling}, \textit{Stir-fry}, and \textit{Cutting}. Each action category forms an assessment task, while SSC models procedural stages within individual executions. Task progression across action categories is therefore distinct from stage progression within a video. The assessment model is updated as new tasks arrive, and evaluation considers both adaptation to incoming actions and retention of previously learned tasks.

\myPara{Metrics.}
We report task accuracy and forgetting. Following standard continual learning evaluation, forgetting measures the average drop from the best historical accuracy to the final accuracy over previous tasks:
\begin{equation}
F=\frac{1}{T-1}\sum_{i=1}^{T-1}
\left(\max_{j\leq T} a_{j,i}-a_{T,i}\right),
\end{equation}
where $a_{j,i}$ is the accuracy on task $i$ after task $j$.

\myPara{Baselines.}
We compare FtP with representative continual learning methods, including EWC~\cite{james2017ewc}, DER++~\cite{buzzega2020dark}, MAGR~\cite{zhou2024magr}, ASAL~\cite{zhou2025asal}, ProNC~\cite{wang2026rethinking}, and STAR~\cite{eskandar2025star}. These methods cover complementary regularization-based, replay-based, and representation-level approaches to continual learning. The Exo/Gaze settings specify input availability, while per-action accuracy and forgetting describe adaptation and retention across the sequence of assessment tasks.

\myPara{Results.}
As shown in \cref{tab:cl_results}, FtP achieves the strongest overall performance and the lowest forgetting under the best Exo/Gaze setting. Compared with the strongest baseline, FtP improves average accuracy from 0.7159 to 0.7620 and reduces forgetting from 0.0783 to 0.0357. These results suggest that stage-level correspondence and alignment-gated invariance remain effective under sequential distribution shifts.

\begin{table}[!t]
    \centering
    \begingroup
    \small %
    \setlength{\tabcolsep}{2pt}
    \begin{tabular*}{\linewidth}{@{\extracolsep{\fill}}ccrrrrr@{}}
    \toprule
    \textbf{Exo} & \textbf{Gaze} & \textbf{Egg} & \textbf{Peel.} & \textbf{Stir.} & \textbf{Cut.} & \textbf{Forget.} \\
    \midrule
    \multicolumn{7}{@{}l@{}}{EWC~\cite{james2017ewc}} \\
    \xmark & \xmark & 0.5557 & 0.6241 & 0.7371 & 0.7877 & 0.1806 \\
    \xmark & \cmark & 0.5252 & 0.5860 & 0.7464 & 0.7853 & 0.2149 \\
    \cmark & \xmark & 0.5765 & 0.6542 & 0.7583 & 0.7874 & 0.1549 \\
    \cmark & \cmark & 0.5409 & 0.6265 & 0.7609 & 0.7869 & 0.1941 \\
    \midrule[0.3pt]
    \multicolumn{7}{@{}l@{}}{DER++~\cite{buzzega2020dark}} \\
    \xmark & \xmark & 0.5461 & 0.5337 & 0.7293 & 0.7755 & 0.2172 \\
    \xmark & \cmark & 0.5835 & 0.5916 & 0.6465 & 0.7898 & 0.2003 \\
    \cmark & \xmark & 0.5583 & 0.5496 & 0.7479 & 0.7747 & 0.1936 \\
    \cmark & \cmark & 0.5965 & 0.6193 & 0.6786 & 0.7874 & 0.1786 \\
    \midrule[0.3pt]
    \multicolumn{7}{@{}l@{}}{MAGR~\cite{zhou2024magr}} \\
    \xmark & \xmark & 0.6757 & 0.6273 & 0.7438 & 0.7791 & 0.1344 \\
    \xmark & \cmark & 0.6391 & 0.5860 & 0.7298 & 0.7909 & 0.1517 \\
    \cmark & \xmark & 0.6678 & 0.6511 & 0.7593 & 0.7767 & 0.1318 \\
    \cmark & \cmark & 0.6600 & 0.6241 & 0.7469 & 0.7929 & 0.1330 \\
    \midrule[0.3pt]
    \multicolumn{7}{@{}l@{}}{ASAL~\cite{zhou2025asal}} \\
    \xmark & \xmark & 0.5774 & 0.5678 & 0.6951 & 0.7872 & 0.1769 \\
    \xmark & \cmark & 0.5591 & 0.5607 & 0.7469 & 0.7841 & 0.2034 \\
    \cmark & \xmark & 0.5991 & 0.6297 & 0.7516 & 0.7849 & 0.1281 \\
    \cmark & \cmark & 0.6087 & 0.6265 & 0.7138 & 0.7639 & 0.1579 \\
    \midrule[0.3pt]
    \multicolumn{7}{@{}l@{}}{STAR~\cite{eskandar2025star}} \\
    \xmark & \xmark & 0.5400 & 0.5932 & 0.7443 & 0.7730 & 0.2066 \\
    \xmark & \cmark & 0.5200 & 0.5805 & 0.7252 & 0.7890 & 0.2232 \\
    \cmark & \xmark & 0.5661 & 0.6209 & 0.7428 & 0.7749 & 0.1763 \\
    \cmark & \cmark & 0.5409 & 0.5876 & 0.7334 & 0.7911 & 0.2019 \\
    \midrule[0.3pt]
    \multicolumn{7}{@{}l@{}}{ProNC~\cite{wang2026rethinking}} \\
    \xmark & \xmark & 0.7017 & 0.6669 & 0.7215 & 0.7407 & 0.0872 \\
    \xmark & \cmark & 0.5496 & 0.6455 & 0.7536 & 0.7415 & 0.1694 \\
    \cmark & \xmark & 0.6670 & \cellcolor{cyan!10}0.7272 & 0.7407 & 0.7286 & 0.0783 \\
    \cmark & \cmark & 0.6078 & 0.6455 & 0.7412 & 0.7393 & 0.1370 \\
    \midrule
    \multicolumn{7}{@{}l@{}}{FtP (Ours)} \\
    \xmark & \xmark & 0.6217 & 0.6130 & 0.7567 & \cellcolor{cyan!10}0.8177 & 0.1622 \\
    \xmark & \cmark & 0.7061 & 0.6947 & 0.7262 & 0.8091 & 0.0915 \\
    \cmark & \xmark & 0.6843 & 0.6875 & 0.7474 & 0.8028 & 0.0992 \\
    \cmark & \cmark & \cellcolor{cyan!10}0.7417 & 0.6749 & \cellcolor{cyan!10}0.8147 & 0.8167 & \cellcolor{cyan!10}0.0357 \\
    \bottomrule
    \end{tabular*}
    \endgroup
    \caption{Continual adaptation under different Exo/Gaze settings. Forgetting denotes the average drop from the best historical accuracy to the final accuracy over previous tasks. Best accuracies and lowest forgetting are highlighted.}
    \label{tab:cl_results}
\end{table}

\section{Complete Diagnostic Visualizations}
\label{app:visualizations}

\begin{figure}[t]
    \begingroup
        \phantomsubcaption\label{fig:tsne_2d_full-a}
        \phantomsubcaption\label{fig:tsne_2d_full-b}
        \phantomsubcaption\label{fig:tsne_2d_full-c}
        \phantomsubcaption\label{fig:tsne_2d_full-d}
    \endgroup
    \centering
    \includegraphics[width=\linewidth]{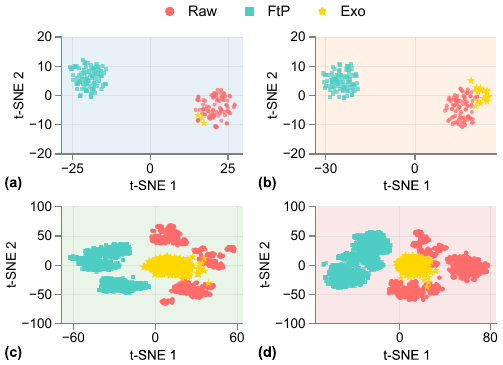}
    \par
    \caption{Complete 2D t-SNE visualizations: (a) Egg Cracking, (b) Peeling, (c) Stir-fry, and (d) Cutting. Circles denote raw ego features, squares denote FtP-refined ego features, and stars denote exocentric references.}
    \label{fig:tsne_2d_full}
\end{figure}

\begin{figure}[t]
    \begingroup
        \phantomsubcaption\label{fig:tsne_3d_full-a}
        \phantomsubcaption\label{fig:tsne_3d_full-b}
        \phantomsubcaption\label{fig:tsne_3d_full-c}
        \phantomsubcaption\label{fig:tsne_3d_full-d}
    \endgroup
    \centering
    \includegraphics[width=0.48\linewidth]{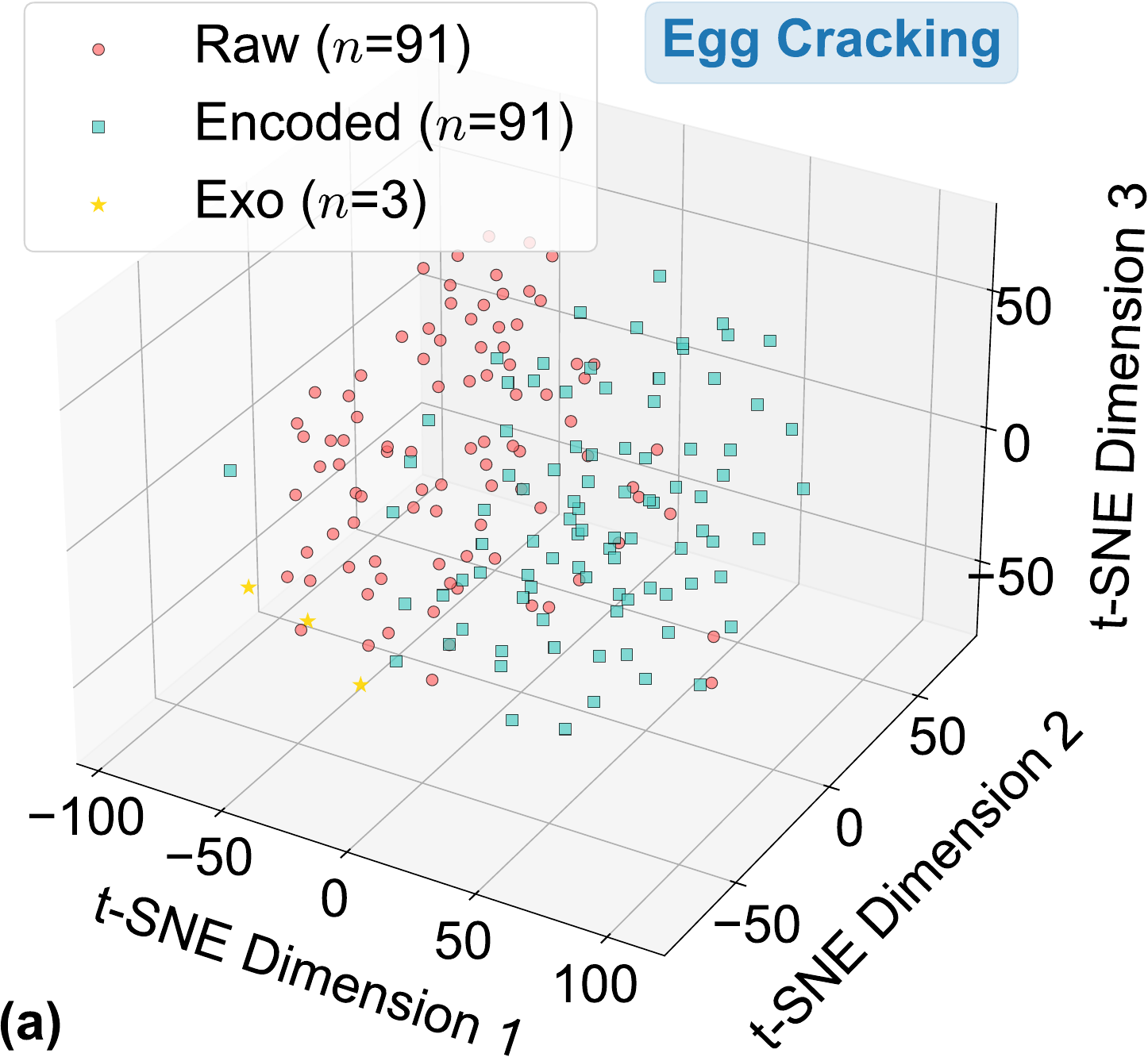}\hfill
    \includegraphics[width=0.48\linewidth]{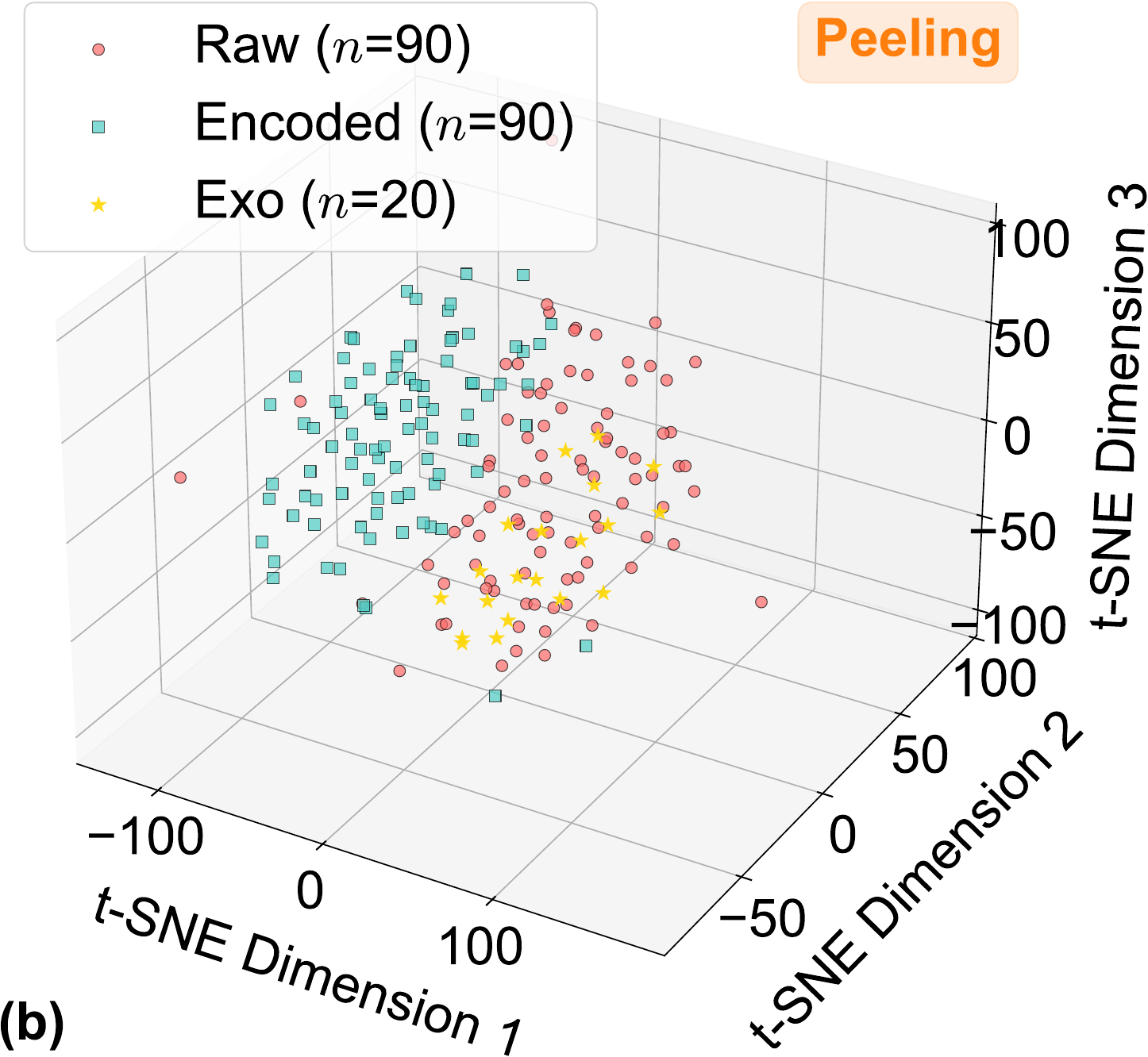}\par
    \includegraphics[width=0.48\linewidth]{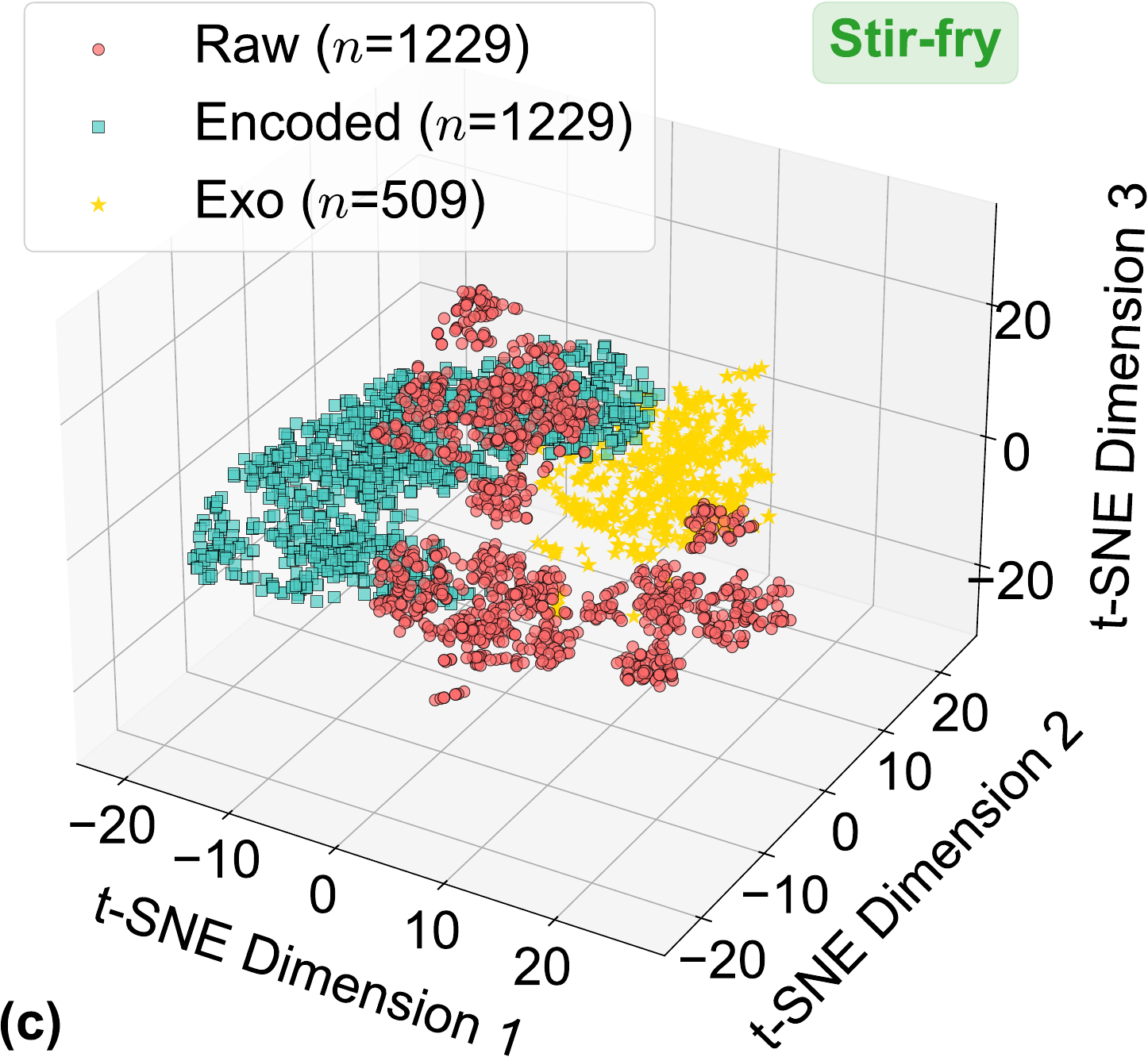}\hfill
    \includegraphics[width=0.48\linewidth]{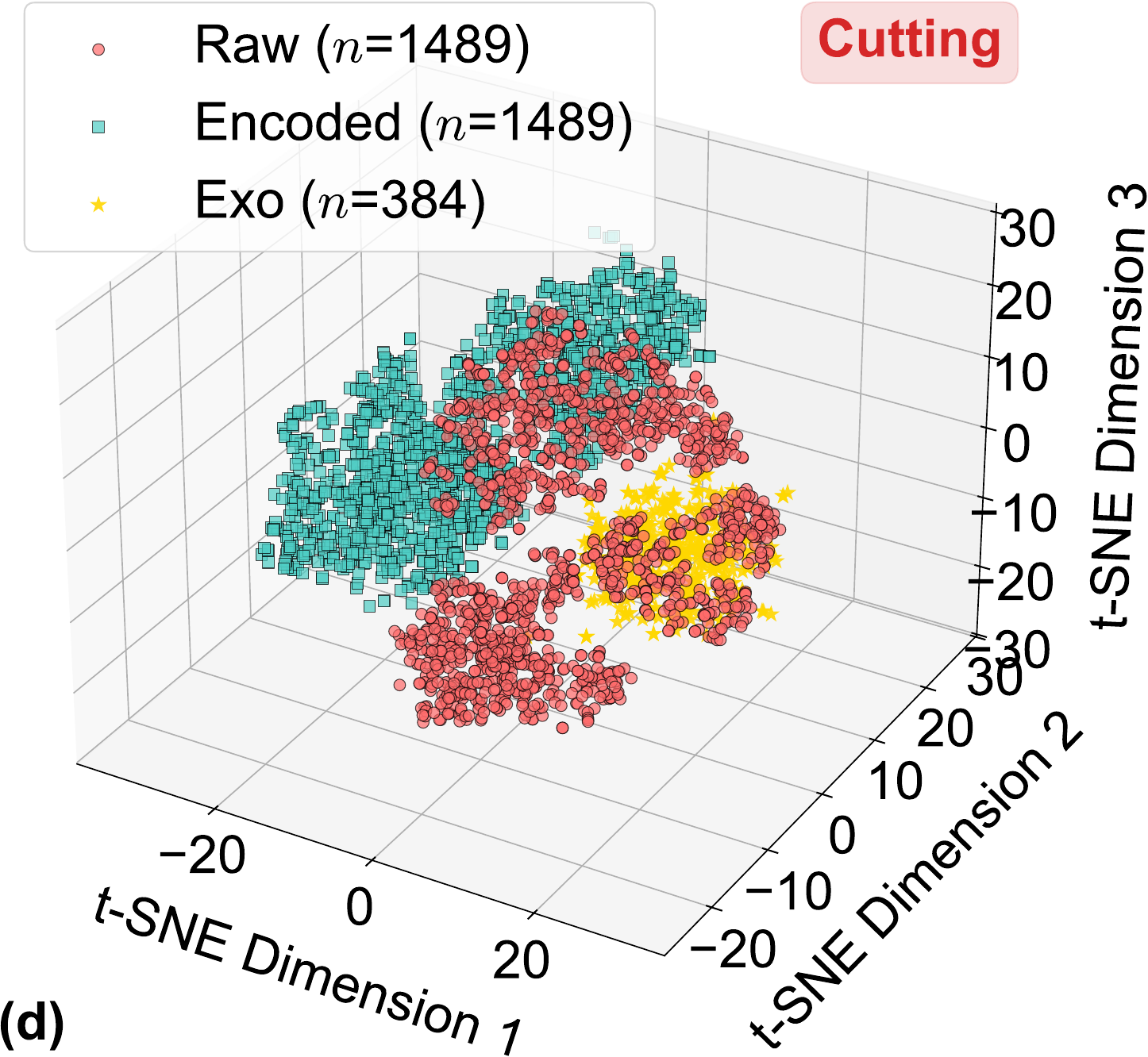}
    \par
    \caption{Complete 3D t-SNE visualizations: (a) Egg Cracking, (b) Peeling, (c) Stir-fry, and (d) Cutting. Raw ego features, FtP-refined ego features, and exocentric references are shown using the original plots and coordinates.}
    \label{fig:tsne_3d_full}
\end{figure}

\cref{fig:tsne_2d_full,fig:tsne_3d_full} extend the main-text feature visualizations to Egg Cracking, Peeling, Stir-fry, and Cutting. In the 2D projections, FtP-refined features form compact regions distinct from the raw features for Egg Cracking and Peeling. Stir-fry and Cutting exhibit several local groups, with refinement changing their arrangement rather than collapsing all clips into a single cluster. These patterns illustrate representation changes across all four actions while retaining variation among executions of the same action.

The interpretation follows the design of FtP. SSC aggregates candidate features relative to demonstration-stage prototypes, while AGVI encourages cross-view consistency at correspondences weighted by posterior confidence. This objective does not require the entire ego feature distribution to overlap the full exocentric distribution. The reference points provide context for the ego--exo setting, while the refined ego features support comparison in the learned representation space. Thus, separation between raw and refined features illustrates the learned transformation rather than a direct measure of global ego--exo distribution alignment.

The 3D projections provide a complementary view of the distribution shapes. Distances, cluster areas, and axis scales depend on the embedding and cannot be compared directly across actions or between the 2D and 3D plots. Moreover, the markers identify feature sources rather than procedural stages or skill labels. Their separation therefore does not establish exact stage correspondence or better/worse discrimination. Together, these plots document feature refinement, while the ranking results and component ablations quantify its contribution to reference-guided skill assessment.

\section{Additional Experimental Results}
\label{app:additional-results}

\myPara{Transformer Backbone.}
\cref{tab:transformer-backbone} compares FtP with PHI and UIL-AQA using VideoMAE-V2 clip features under the same training budget. Both baselines are adapted to the same feature setting. The backbone supplies the clip representation, while FtP retains demonstration-conditioned stage construction, ordered correspondence estimation, and confidence-weighted cross-view learning. This comparison therefore examines the assessment methods under a shared feature representation. FtP improves average accuracy by 1.89 percentage points over UIL-AQA, retaining its ranking advantage with a Transformer feature extractor.

\begin{table}[!ht]
    \centering
    \begingroup
    \small %
    \setlength{\tabcolsep}{6pt}
    \begin{tabular}{@{}lr@{}}
    \toprule
    \textbf{Method} & \textbf{Avg. (\%)} \\
    \midrule
    PHI~\cite{zhou2025phi} & 82.95 \\
    UIL-AQA~\cite{dong2026uila} & 83.16 \\
    \midrule
    FtP (Ours) & \cellcolor{cyan!10}85.05 \\
    \bottomrule
    \end{tabular}
    \endgroup
    \caption{Average accuracy on EgoExoLearn using VideoMAE-V2 features under the same training budget.}
    \label{tab:transformer-backbone}
\end{table}

\myPara{Confidence Gating.}
\cref{tab:gating-entropy} isolates confidence weighting by retaining SSC and both AGVI terms while setting every stage weight to $\rho_k=1$. The uniform-gate variant preserves the stage-matched positive pairs and video-level contrast, so its difference from full FtP reflects the use of correspondence confidence. Its accuracy is close to that obtained without AGVI, while the full model performs substantially better. This comparison supports weighting stage-level contrast by posterior confidence rather than treating every estimated correspondence as equally reliable during training.

\myPara{Entropy Regularization.}
Removing the negative-entropy term while retaining confidence gating gives 96.22\%, compared with 96.59\% for full FtP. Its smaller effect is consistent with a supporting role in smoothing the correspondence posterior. The term discourages uniformly concentrated rows, while the stage-order prior and ranking objective guide useful matches. Confidence gating remains the mechanism that controls how strongly each stage contributes to cross-view contrastive learning at the matched procedural stages.

\begin{table}[!ht]
    \centering
    \begingroup
    \small %
    \setlength{\tabcolsep}{6pt}
    \begin{tabular}{@{}lr@{}}
    \toprule
    \textbf{Variant} & \textbf{Avg. (\%)} \\
    \midrule
    Full FtP & \cellcolor{cyan!10}96.59 \\
    \midrule
    Uniform gate ($\rho_k=1$) & 94.78 \\
    Without AGVI & 94.55 \\
    Without entropy regularization & 96.22 \\
    \bottomrule
    \end{tabular}
    \endgroup
    \caption{Confidence gating and entropy regularization on EgoExoLearn. The uniform-gate variant retains both AGVI terms and uses the same stage-matched positives.}
    \label{tab:gating-entropy}
\end{table}

\FloatBarrier
\section{Additional Discussion}
\label{app:discussion}

\myPara{Design Rationale of SSC.}
SSC is designed for reference-guided skill assessment, where learner executions should be compared relative to a fixed demonstration. Unlike generic sequence-alignment methods such as DTW or Soft-DTW, SSC first discovers latent procedural stages from the demonstration and uses them as correspondence anchors. It then marginalizes over valid ordered paths through a forward--backward formulation, producing soft stage-to-clip posteriors rather than a single hard alignment. This design provides a structured correspondence signal for comparing corresponding procedural stages across executions.

\myPara{Computational Complexity of AGVI.}
AGVI operates on the stage-consistent representations produced by SSC and is applied only during training. Given $K$ stages and feature dimension $d$, the video-level contrastive term scales with the number of videos in the mini-batch, while the stage-level term scales with $K$ selected correspondences per video. Since $K$ is small in practice, the additional training cost is limited. At inference, AGVI introduces no extra computation; FtP only uses SSC-based aligned features and the scoring network for reference-guided skill prediction.

\myPara{Confidence Weighting and Scoring.}
AGVI uses posterior entropy as a reliability proxy for stage contrast. Its weights affect the contrastive objective, while scoring continues to use all stage-consistent features aggregated by SSC. A diffuse posterior over a long stage can therefore receive less contrastive weight without removing that stage from assessment. Stop-gradient through the confidence weights also prevents the contrastive loss from directly sharpening the posterior to amplify its own contribution. The ungated comparison in the main text isolates this weighting mechanism while retaining the same stage-matched positive pairs.

\myPara{Scope of Ordered Correspondence.}
SSC assumes that learner executions follow the same coarse stage order as the demonstration. Marginalizing over alternative ordered paths accommodates pace variation, unequal stage durations, and ambiguous boundaries without requiring frame-level synchronization. The lattice still preserves stage order, so substantial step reordering or missing demonstration stages may leave no reliable ordered correspondence. The current results therefore support comparison of procedures with a shared coarse progression. Targeted evaluations with missing steps, reordered steps, and unrelated prefixes would further distinguish tolerance to timing variation from robustness to changes in procedural structure across executions.

\end{document}